\documentclass[journal]{IEEEtran}
\usepackage{amsmath,amsfonts}
\usepackage{algorithmic}
\usepackage{algorithm}
\usepackage{array}
\usepackage[caption=false,font=normalsize,labelfont=sf,textfont=sf]{subfig}
\usepackage[colorlinks=true, citecolor=blue]{hyperref}
\usepackage{textcomp}
\usepackage{stfloats}
\usepackage{url}
\usepackage{verbatim}
\usepackage{graphicx}
\usepackage{cite}
\usepackage{multirow}
\usepackage{booktabs}
\usepackage{xcolor}
\usepackage{wrapfig}
\usepackage[table]{xcolor}
\begin{document}
\bstctlcite{IEEEexample:BSTcontrol}

\title{From Event to Representation: Exploiting Event-Driven Interaction \\ Modeling in Multi-event Video-Text Retrieval}

\author{Hou Xia, Zheren Fu, Fangcan Ling, Zhendong Mao*, \textit{Member, IEEE}
      
\thanks{
This research is supported by National Natural Science Foundation of China (62625119, 62602626, U26A2078), Postdoctoral Fellowship Program of CPSF under Grant Number GZC20260860, 2026M803545 and Fundamental and Interdisciplinary Disciplines Breakthrough Plan of the Ministry of Education of China under No.JYB2025XDXM103.

Hou Xia, Zheren Fu, Fangcan Ling and Zhendong Mao are with the School of Cyberspace Science and
Technology, University of Science and Technology of China, Hefei 230027, China (e-mail: overwhelmed@mail.ustc.edu.cn, fzr@mail.ustc.edu.cn, lfc200250@mail.ustc.edu.cn, zdmao@ustc.edu.cn).}
\thanks{*Corresponding author: Zhendong Mao.
}}

\markboth{IEEE TRANSACTIONS ON MULTIMEDIA, VOL. *, NO. *, June 2026}%
{}

\maketitle

\begin{abstract}
Multi-event Video-Text Retrieval (MeVTR) aims to retrieve untrimmed videos in which only a specific moment is relevant to the given query text. 
Due to the unknown locations and durations of target segments in the video, existing methods generally focus on constructing exquisite sliding windows of different sizes to capture all potential events.
They then separately aggregate the frames within each individual proposal to generate event-level representations for subsequent event-text alignment.
However, this paradigm suffers from two major limitations. On one hand, the exhaustive window-search mechanism inevitably leads to severe computational inefficiency due to the massive redundancy in the generated proposals. On the other hand, these methods fail to model sufficient inter- and intra-event interactions, ultimately resulting in impoverished event representations for accurate alignment.
In this paper, we explore a paradigm shift toward event interaction modeling rather than exhaustive event enumeration.
Under this core philosophy, we use a heuristic method to partition the video into succinct events, instead of relying on excessive event proposals. 
We introduce an Event-driven Representation (EvRep) learning framework, which (1) adaptively divides the video into several key events, (2) explicitly facilitates the event interaction with our tailored event-driven interaction modeling module, and (3) hierarchically discriminates the event relations and revises video-text alignment. 
Extensive experiments demonstrate the effectiveness of our approach, which outperforms the state-of-the-art methods on three datasets and two commonly used backbones.
\end{abstract}


\section{Introduction}
\label{sec:intro}

\begin{figure}[t]
  \centering
   \includegraphics[width=0.99\linewidth]{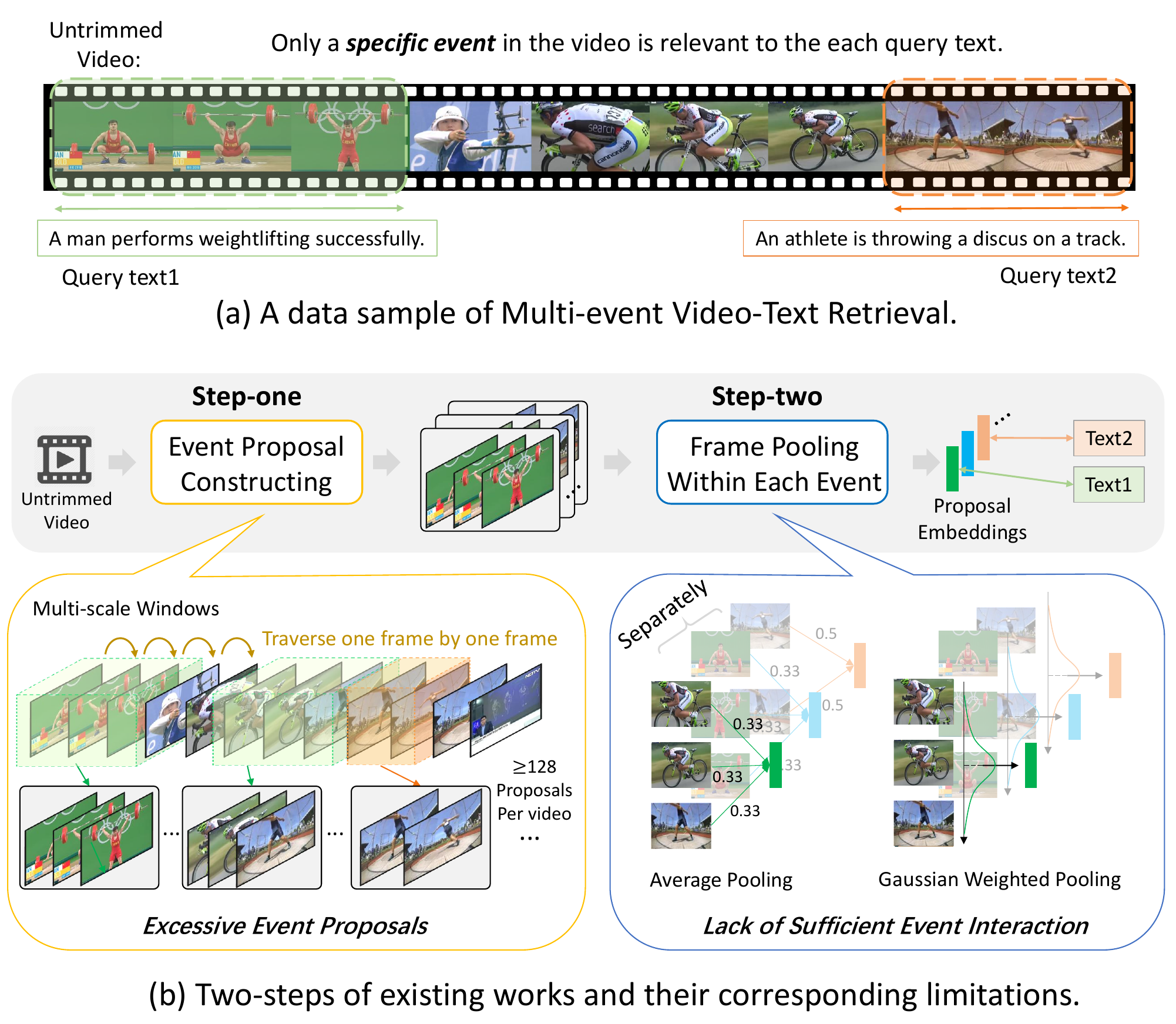}
   \caption{
   (a) An illustrative data sample of Multi-event Video-Text Retrieval (MeVTR). Reflecting a more realistic scenario, the target video is untrimmed and highly heterogeneous, containing substantial query-irrelevant content.
   (b) Previous methods typically adopt a two-stage pipeline.
   First, they traverse the sampled frame sequence using elaborately crafted sliding windows to generate exhaustive candidate proposals, which inevitably results in excessive proposal redundancy.
   Second, they aggregate contextual frame features within each proposal separately via average pooling or heuristic pooling strategies to obtain the proposal embeddings. However, this paradigm suffers from a lack of sufficient inter- and intra-event interactions.
   }
   \label{fig:1}
\end{figure}

Multi-event Video-Text Retrieval (MeVTR) \cite{zhang2023mevtr} aims to retrieve untrimmed videos in which only a specific moment corresponds to the query text. As illustrated in Fig. \ref{fig:1} (a), the query target's event occupies just a fraction of the video, leaving the remaining segments irrelevant.
It is more challenging than traditional video-text retrieval (VTR) \cite{wang2022align}, \cite{shu2024mac, dong2021dual}, in which videos are pre-trimmed to a short duration, and text is supposed to be fully matched to the whole video.
By better reflecting the complexity of real-world video search, MeVTR has attracted considerable attention, alongside adjacent efforts in partially relevant video retrieval (PRVR) \cite{prvr}, \cite{li2025enhancing}.

In the MeVTR setting, the location and duration of the target event are unknown, making it closely related to the video moment retrieval (VMR) \cite{huo2023semantic,liu2025context}. Inspired by the success of moment localization techniques in VMR, previous MeVTR methods typically focus on accurately extracting relevant video segments, generally by enumerating candidate moments using multi-scale sliding windows. 
Specifically, they usually follow a two-stage pipeline.
First, to capture the potential target event, they introduce carefully crafted sliding windows to exhaustively traverse the video sequence, treating the set of frames within each window as a candidate segment.
This exhaustive search strategy enables the model to accurately localize the key events.
For example, MS-SL \cite{prvr} and DL-DKD \cite{dong2023dl-dkd} employ multi-scale windows to sample video clips as proposals. GMMFormers \cite{wang2024gmmformer,wang2024gmmformerv2} utilize adaptively aggregated Gaussian windows to generate proposals.
After constructing the exhaustive set of event proposals, previous works typically pool the contextual frame features within each proposal to obtain proposal embeddings for subsequent event-text alignment.
For instance, some approaches \cite{prvr,dong2023dl-dkd} apply average pooling and others \cite{jiang2023pean,chen2023jsg} adopt Gaussian weighted pooling to better capture the temporal structure of events.

\begin{figure}[t]
  \centering
   \includegraphics[width=0.99\linewidth]{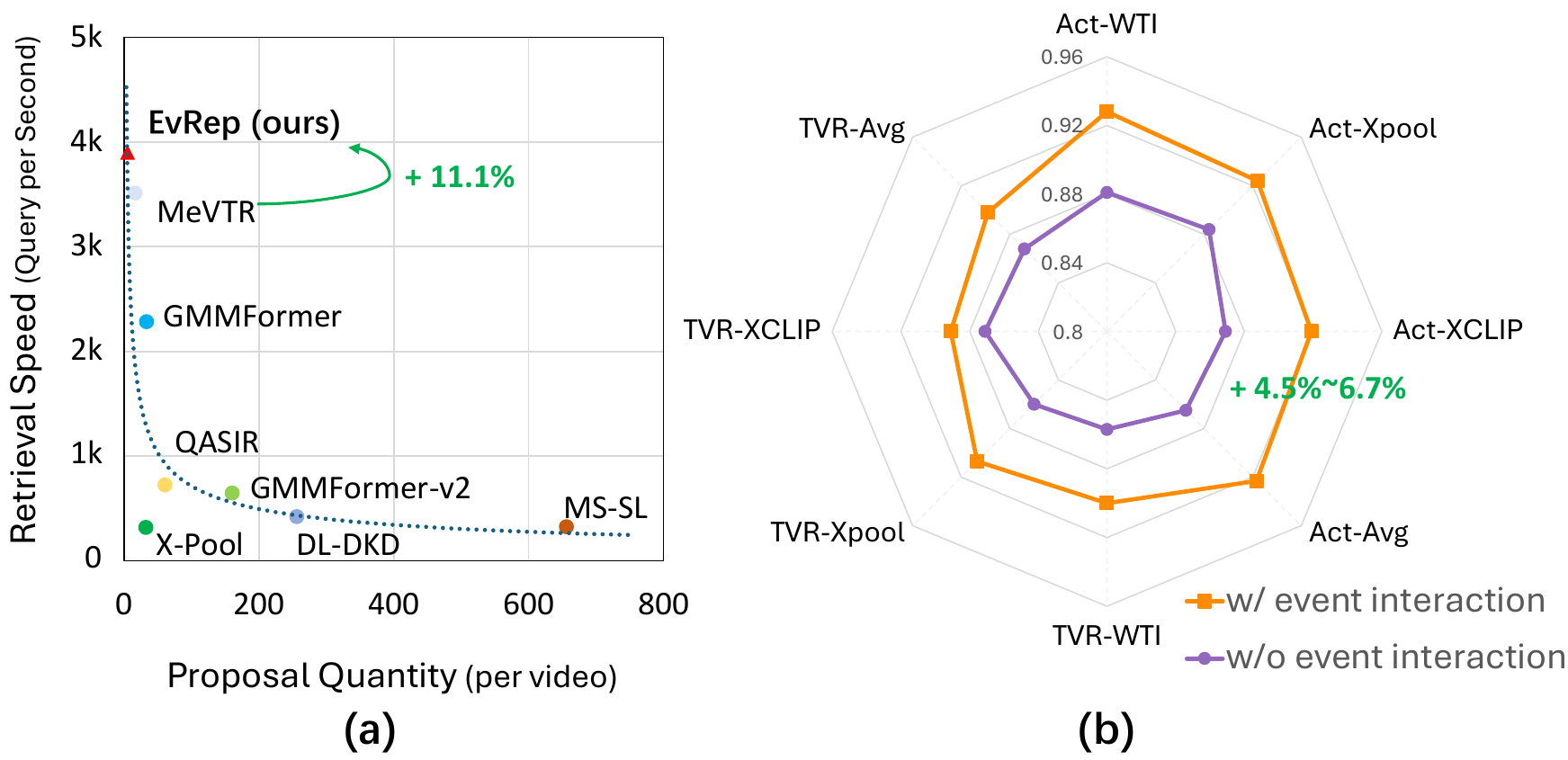}
   \caption{
   (a) Proposal quantity versus retrieval speed.
   Excessive proposals can significantly degrade the retrieval speed, as all proposal embeddings need to be stored and accessed during retrieval.
   (b) Cross-modal representation alignment degree (CRAD) comparison of methods with/without event interaction.
   The lack of event interaction leads to insufficient event representations for cross-modal alignment.
   Description of CRAD is presented in the Appendix.
   }
   \label{fig:1-1}
\end{figure}

Although these works have achieved promising progress in addressing the challenge of unknown target segments, they commonly suffer from two limitations.
\textit{(1) Excessive event proposals.} 
By traversing the video sequence frame by frame with sliding windows of various sizes, these methods can theoretically localize target segments accurately. However, this comes at the cost of generating an excessive number of proposals \cite{prvr,chen2023jsg,dong2023dl-dkd}.
For instance, GMMFormer \cite{wang2024gmmformer} generates a proposal embedding at every frame position, yielding over 128 proposals per video.
All proposal embeddings need to be stored and accessed during retrieval, consequently resulting in limited retrieval speed, as analysed in Fig. \ref{fig:1-1} (a).
\textit{(2) Lack of inter- and intra-event interaction.}
As demonstrated in Fig. \ref{fig:1}(b), previous methods handle each constructed proposal in a relatively straightforward manner by pooling the frame features within each proposal. They fail to sufficiently explore event interactions for representation learning.
Meanwhile, the massive number of proposals generated through exhaustive traversal inherently hinders in-depth modeling for all proposals.
For example, works \cite{prvr,dong2023dl-dkd,zhang2023mevtr,chen2023jsg} directly pool frame features as event representation, regarding events as bags of frames.
Given the crucial role of representation modeling in cross-modal alignment \cite{10297411,chen2020simple}, 
inadequate modeling of event relationships and insufficient mining of salient event semantics can lead to suboptimal event representations for event-text alignment, as analysed in Fig. \ref{fig:1-1} (b).

Unlike previous methods, we do not place primary emphasis on precise event boundary localization. Instead, we explore adopting a lightweight video partitioning strategy and shift the focus toward event representation modeling and cross-modal alignment. Our goal is to capture the principal events of a video using only a small number of compact event representations, thereby substantially improving efficiency while maintaining competitive retrieval performance.

To this end, we propose a novel Event-driven Representation (EvRep) learning framework, which applies a lightweight method to divide the video into several events, rather than constructing excessive event proposals.
As illustrated in Fig. \ref{fig:2}, EvRep consists of two branches: an event-level branch and a video-level branch. For event modeling, we first divide the video into several non-overlapping key events based on inter-frame semantic disparity. Then, we propose an Event-Driven Interaction (EDI) module. Guided by our tailored interaction mechanism, EDI facilitates intra-event interaction and restricts arbitrary inter-event interactions to mine salient semantics within events and enhance discriminative event representations.
Next, we introduce the hierarchical event relations learning module to precisely capture the hierarchical matching relations between various events and text.
In the video-level branch, we use event cross-modal relations to revise video-text alignment, mitigating the gap between classical supervised learning and the weakly correlated scenario of MeVTR.
Benefiting from the complementary two branches, EvRep achieves high retrieval speed and outperforms previous methods. 
Our contributions are summarized as follows:
\begin{itemize}
    \item We explore a paradigm shift by improving MeVTR through comprehensive interaction modeling and hierarchical relations learning of events obtained by a lightweight method, rather than relying on constructing excessive event proposals with precise boundaries.
    \item We propose an event-driven representation learning framework with two interoperable branches, i.e., an event branch and a video branch, featuring an event-aware interaction module, hierarchical event-text alignment, and event-revised video-text alignment.
    \item Experiments on three datasets and two common backbones show EvRep's superior effectiveness and efficiency over previous methods, and extensive ablations and visualizations confirm the effectiveness of each proposed module and the interpretability of our approach.
\end{itemize}

\section{Related Work}
\label{sec:related work}

\subsection{Video-Text Retrieval} 
Video-Text Retrieval (VTR)~\cite{miech2018learning} aims to retrieve relevant videos from a set of pre-trimmed videos using a given textual description. 
Early works in video-text retrieval primarily relied on fusing off-the-shelf multi-modal expert features or learning global-local alignments (e.g., CE \cite{liu2019use}, MMT \cite{gabeur2020multi}, Dual Encoding \cite{dong2021dual}). 
The paradigm then shifted towards end-to-end video-language pre-training on large-scale datasets like HowTo100M \cite{HowTo100M}. 
Since the advent of the groundbreaking image-text contrastive model CLIP \cite{clip}, a massive body of work has sought to adapt its powerful representations to the video domain. Methods such as CLIP4Clip \cite{luo2022clip4clip}, CLIP-ViP \cite{xue2022clip-vip}, TDB-TAB \cite{9973385} and Prompt Switch \cite{PromptSwitch} introduced various temporal pooling, proxy mechanisms, and prompt cubes to efficiently aggregate frame-level features into global video representations. To address the challenge of fine-grained video-text alignment, models like X-Pool \cite{gorti2022x}, X-CLIP \cite{xclip}, and Disentangled Representation \cite{drl} explored cross-modal attention, multi-grained contrast, and token-wise interactions. 
Besides, some works like RVTR \cite{10024790} are devoted to noisy pair calibration.
Although VTR research has advanced considerably in video-text alignment, recent studies \cite{zhang2023mevtr, prvr} reveal a discrepancy between VTR setups and real-world scenarios.
Real-world videos are typically untrimmed and comprise sequential, unrelated, and discontinuous events, causing traditional VTR methods to underperform.
Consequently, more practical tasks like multi-event video-text retrieval and partially relevant video retrieval have been proposed.

\begin{figure*}[t]
\centering
\includegraphics[width=0.95\textwidth]{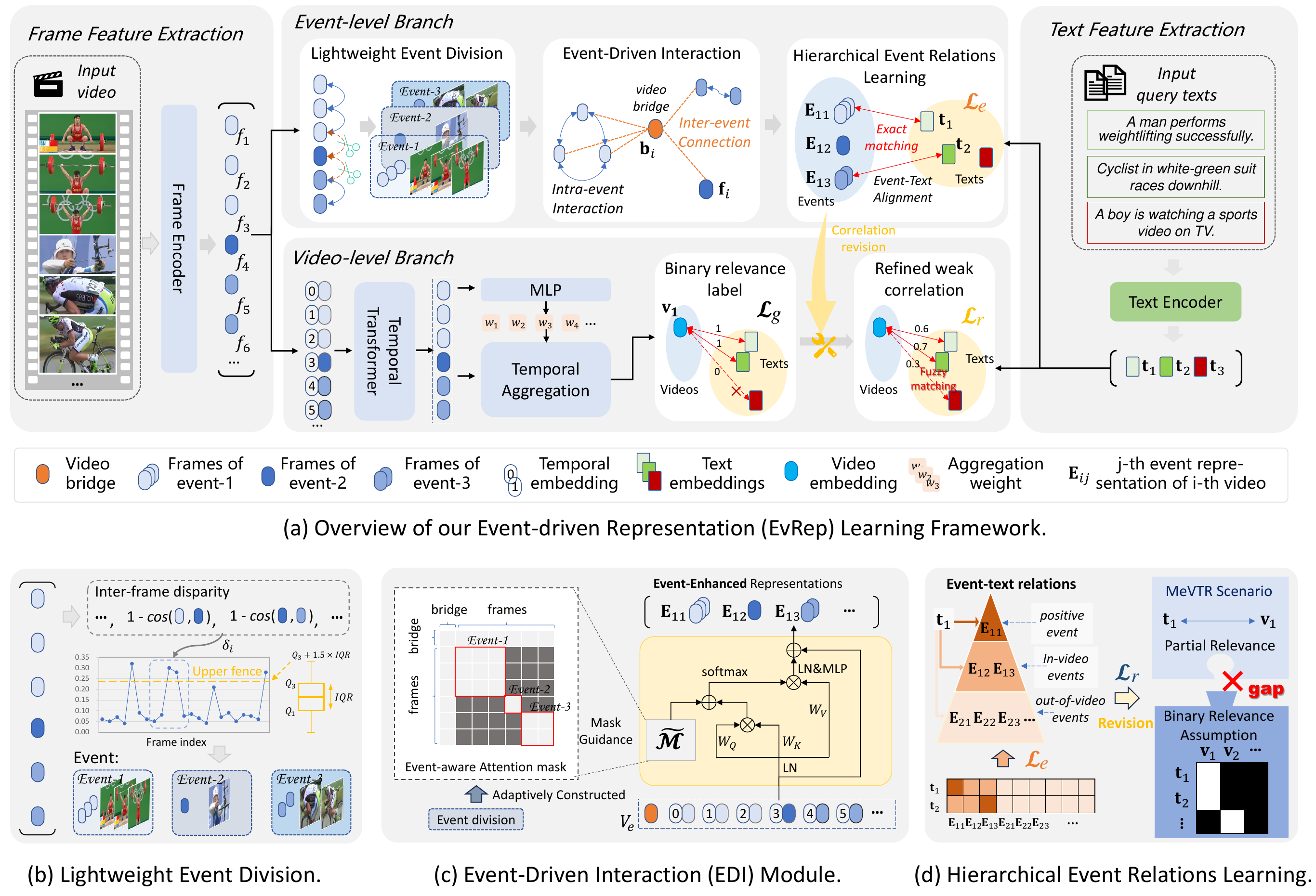} 
\caption{(a) Overview of our Event-driven Representation (EvRep) learning framework. Given video frames and various query texts, we first use a frame encoder and a text encoder to extract visual frame features and textual sentence features, respectively. 
Then, in the event-level branch, we exploit a lightweight method to divide the frames into several events (three here for simplicity). 
Next, we propose the Event-Driven Interaction (EDI) module to spontaneously mine salient semantics within events and enhance discriminative event representations by regulating inter- and intra-event interaction guided by an adaptively constructed attention mask. 
The hierarchical event relations learning module is designed to learn the hierarchical matching relations in event-text. In the video-level branch, frame embeddings are aggregated and aligned with textual sentence embedding under the supervision of the revised fuzzy matching signal. 
(b), (c), and (d) are detailed diagrams of our event division module, EDI module, and hierarchical event relations learning module, respectively.
}
\label{fig:2}
\end{figure*}

\subsection{Multi-event Video-Text Retrieval} 
To bridge the gap between the conventional VTR task and real-world scenarios, pioneering studies introduced more practical retrieval settings. \cite{zhang2023mevtr} proposed multi-event video-text retrieval (MeVTR), and \cite{prvr} introduced partially relevant video retrieval (PRVR). Although named differently, they essentially target the same scenario.
Since we are motivated to enhance this scenario from the perspective of event modeling, we collectively refer to it as multi-event video-text retrieval.
Given that the location and duration of the target event are unknown, many works focus on accurately capturing the target segment, inspired by video moment retrieval \cite{huo2023semantic,liu2025context}.
MS-SL \cite{prvr, chen2025prvr} proposes a multi-scale sliding window strategy to construct candidate segment proposals. 
DL-DKD \cite{dong2023dl-dkd} introduces CLIP as a teacher model to help locate the query-related segment.
GMMFormers \cite{wang2024gmmformer, wang2024gmmformerv2} propose a Gaussian-Mixture-Model based transformer to construct clips implicitly to flexibly capture uncertain moments.
Besides, other works \cite{jiang2023pean,chen2023jsg} propose coarse-to-fine Gaussian weighted pooling methods to localize the target clips.
Recent works \cite{zhang2025multi,li2025enhancing} focus on various fields, e.g., ARL \cite{cho2025ambiguity} combats ambiguity in labeled relationships; ALA \cite{jun2025bridging} decomposes the sentence to align the content granularity;
RAL \cite{ral} models uncertainty in partial-relevance alignment through probabilistic representations;
Prototypes \cite{prototypes} and AMDNet \cite{11086387} delve into efficient MeVTR retrieval; 
MVT-RG \cite{11249718} jointly addresses multi-event video-text retrieval and grounding;
UEM \cite{11210135} introduces the progressive grouped segmentation to formulate event boundaries;
ProPy \cite{propy} constructs a prompt pyramid based on segment duration and temporal position to model multi-granularity events and their interactions;
and HLFormer \cite{li2025enhancing} exploits hyperbolic learning for hierarchical structure modeling.
Unlike prior works, we do not pursue perfect event boundary extraction. Instead, we shift the focus to event representation learning and video-text alignment refinement.

\subsection{Event-centric Learning}
\label{sec:event-aware-learning}
An event refers to a visual activity occurring within a specific video segment, which is widely studied in video understanding \cite{soldan2021vlg}, \cite{xia2026videolevelgauge}, \cite{guo2026phaselora}.
Event-centric learning generally involves event division, representation learning, and relation modeling.
There are three commonly studied training-free event division methods.
(1) Even division, which uniformly splits videos into segments \cite{ma2024ea-vtr}, \cite{weng2024longvlm}, \cite{hannan2023rgnet}, \cite{zhang2023simple}.
(2) Clustering-based division, which groups frames based on visual similarity \cite{zhang2023mevtr}, \cite{wang2025videotree}, \cite{park2024too}. 
(3) Contrastive kernel, which identifies boundaries from frame-wise similarity matrices \cite{jang2023knowing}, \cite{hou2024event}, \cite{kang2022uboco}.
Other methods learn event boundaries through supervised \cite{li2021temporal} or unsupervised training \cite{kumar2022unsupervised}, \cite{swetha2021unsupervised}, or leverage dataset-specific priors~\cite{du2022fast}.
Beyond event division, event representation learning aims to capture event-level semantics, while relation modeling explores semantic relationships among events.
For instance, Zheng et al.~\cite{zheng2025hierarchical} introduce hierarchical event memory to preserve long-term event information for online video temporal grounding.
In the cross-modal domain, language descriptions have also been leveraged to facilitate event learning~\cite{11249718,11210135,liu2025context}.
With a heuristic event division method, we focus on comprehensive event interaction modeling and hierarchical event-text relation learning to refine video-text alignment.
\section{Methodology}
\label{sec:method}

An overview of our approach is depicted in Fig. \ref{fig:2}. 
In this section, we first introduce feature extraction in Sec. \ref{sec:feature}. Then, we elaborate on our lightweight event division and event-driven interaction module in Sec. \ref{sec:event_split} and Sec. \ref{sec:event}. Next, we describe the hierarchical event relations learning in Sec. \ref{sec:event-text similarity} and inference optimization in Sec. \ref{sec:inference}.

\subsection{Feature Extraction}
\label{sec:feature}

We describe the visual feature  and textual feature extraction, taking CLIP~\cite{clip} as the backbone for example.

\textbf{Visual Feature.}
Given an untrimmed video $\mathcal{V}$, we first uniformly sample $N$ frames from the original video $\mathcal{V}=\{v_{i}\}_{i=1}^{N}$. Then we apply CLIP's image encoder $\phi$ as the frame encoder to extract each frame feature individually: $\mathbf{f}_{i}=\phi(v_{i})$. The visual feature is denoted as $V = \{{\bf f}_{1}, \ldots, \mathbf{f}_{N}\} \in \mathbb{R}^{N\times d}$, where $d$ is the dimension of frame feature. 

\textbf{Textual Feature.}
Given a query text $\mathcal{T}$, we use CLIP's text encoder $\psi$ to generate the text feature. Following CLIP~\cite{clip}, the [CLS] token from the last layer is taken as the textual sentence feature, denoted as $\mathbf{t}=\psi(\mathcal{T}) \in \mathbb{R}^{d}$.

\subsection{Lightweight Event Division}
\label{sec:event_split}

After extracting frame features, we exploit a lightweight method to adaptively divide the video frames into several non-overlapping events based on inter-frame semantic disparity, as illustrated in Fig. \ref{fig:2} (b).

Specifically, given $N$ frame features, we compute the semantic disparity between adjacent frames: $\delta_i=1-cos({\bf f}_{i}, {\bf f}_{i+1})$, $i$=$1, ..., N-1$, where $cos$ represents cosine similarity. Event boundary detection is formulated as an outlier identification problem over $\{\delta_i\}_{i=1}^{N-1}$, using the Interquartile Range (IQR) method~\cite{boukerche2020outlier}, a statistical approach in outlier detection. An adaptive “upper fence” is calculated as: $\tau=Q_3+1.5\times IQR$, where $IQR=Q_3-Q1$ denotes the difference between the third quartile $Q_3$ and the first quartile $Q1$. The $i$-th frame is recognized as an event endpoint whenever $\delta_i>\tau$.
Finally, we obtain the division result $\{E_{1}, ..., E_{K}\}$, where ${E}_{k}$ denotes an event that contains several frames.

Event division is widely studied~\cite{2018_vcmr,xiao2025event}, as reviewed in Sec. \ref{sec:event-aware-learning}. 
In this paper, we do not pursue perfect event boundary extraction and exploit a lightweight method to divide videos into events.
It is a preliminary step of our approach and can be replaced by different division methods.
Comprehensive analysis of the impact of event division on EvRep is conducted in Sec. \ref{sec:mian_result}.

\subsection{Event-Driven Interaction}
\label{sec:event}

Given the preliminary event division, we propose a spontaneous Event-Driven Interaction (EDI) module to facilitate adequate intra-event interaction and restrict arbitrary inter-event interaction, explicitly mining salient semantics within events and enhancing discrimination between events.

As illustrated in Fig. \ref{fig:2} (c), given frame features of events, we first add temporal embeddings~\cite{luo2022clip4clip} to frame features. 
Then we concatenate them with a set of trainable vectors termed event bridge tokens, which serve as proxies for inter-event interaction. 
This can be formulated as:
$V_{e} = [ \{\mathbf{b}_{i}\}_{i=1}^{M}; \{\mathbf{f}_{i}\}_{i=1}^{N}+\mathbf{T}]$, 
where $[;]$ denotes feature concatenation, $M$ specifies the number of event bridge tokens $\{\mathbf{b}_{i}\}_{i=1}^{M}$, and $\mathbf{T}$ are the learnable temporal position embeddings. 

Next, we feed $V_{e}$ into a transformer encoder~\cite{vaswani2017attention} for inter- and intra-event interaction. 
Vanilla transformer attention operates on all input features; this indiscriminate interaction can blur distinctions between event representations.
Inspired by sparse attention strategies \cite{zaheer2020big, xue2022clip-vip} like Longformer \cite{beltagy2020longformer}, we introduce an event-aware attention mask $\mathcal{M} \in \{1, 0\}^{(M+N)\times (M+N)}$, where 1/0 represents being included/excluded from the attention calculation.
$\mathcal{M}$ is adaptively constructed based on event division to regulate event-level interaction patterns, 
as illustrated in Fig. \ref{fig:2} (c).

To be specific, given $V_{e} \in \mathbb{R}^{(M+N)\times d}$, we first project $V_{e}$ to queries and key-value pairs via:
\begin{equation}
\begin{aligned}
    V_{e}^{Q}={\rm LN}(V_{e})W_{Q}, \\
        V_{e}^{K}={\rm LN}(V_{e})W_{K}, \\
        V_{e}^{V}={\rm LN}(V_{e})W_{V}, 
\end{aligned}
	\label{eq:eaem0}
\end{equation}
where LN is a Layer Normalization layer~\cite{ba2016layer} and $W_{Q}$, $W_{K}$ and $W_{V}$ are projection matrices in $\mathbb{R}^{d\times d}$, which are initialized as identity matrices to ensure a smooth start \cite{hu2022lora}.
The dot product attention is constrained using an additive mask
$\widetilde{\mathcal{M}}$, derived from the binary mask
$\mathcal{M}$ by setting excluded positions to $-10^9$
and allowed positions to $0$. The masked attention is computed as:
\begin{equation}
    V_{e}^{attn} = {\rm softmax} \left(
    \frac{V_{e}^{Q}(V_{e}^{K})^{T}}{\sqrt{d}}
    + \widetilde{\mathcal{M}}
    \right) V_{e}^{V},
    \label{eq:eaem1}
\end{equation}
\begin{equation}
    \tilde{V}_{e} = {\rm MLP}({\rm LN}(V_{e}^{attn}))+V_{e}^{attn},
	\label{eq:eaem2}
\end{equation}
In the attention calculation of each layer, event bridge tokens attend to all frames, while frames only attend to frames in the same event plus bridge tokens. 
As such, the indiscriminate interaction between events is restricted while interaction within events is promoted. 
Four such Transformer layers are stacked to achieve sufficient event modeling.
Finally, we take out the frame representations from $\tilde{V}_{e}$, 
and the whole process of EDI is formulated as:
\begin{equation}
		\{\mathbf{E}_{k}\}_{k=1}^{K} = {\rm EDI}(\mathcal{M}, [ \{\mathbf{b}_{i}\}_{i=1}^{M}; \{\mathbf{f}_{i}\}_{i=1}^{N}+\mathbf{T} ]),
	\label{eq:eaem3}
\end{equation}

\noindent
where $\mathbf{E}_{k}$ is the enhanced representation of event and contains several compact frame representations.

\subsection{Hierarchical Event Relations Learning}
\label{sec:event-text similarity}
Given an enhanced event representation $\mathbf{E}_{k}$ and a text feature $\mathbf{t}$,
we propose to learn the hierarchical matching relations in event-text and use them to revise the video-text alignment.

\subsubsection{Hierarchical Event-Text Alignment}
For event relations learning, we first average frame embeddings within each event and compute event-text similarity $S(\mathbf{t},\mathbf{E}_{k})$ by cosine similarity.
Then, we propose the hierarchical event-text objective to align the events with the relevant texts.
First, we distinguish the similarity between the text and its relevant event from those between the text and other in-batch events, defined as:
\begin{equation}
    \begin{aligned}
		\mathcal{L}_{ei-t2v} = -\frac{1}{B}\sum_{i=1}^{B}\log\frac{{\rm exp}(S_{max}(\mathbf{t}_{i},\mathbf{E}_{ik}))}{\sum_{j}^{B}\sum_{k}^{K}{\rm exp}(S(\mathbf{t}_{i},\mathbf{E}_{jk}))},
        \end{aligned}
	\label{eq:losse1}
\end{equation}
where $B$ is the batch size and $\mathbf{E}_{ik}$ denotes the \textit{k}-th event of the \textit{i}-th video. 
Then, the in-video events are distinguished from out-of-video events:
\begin{equation}
    \begin{aligned}
        \mathcal{L}_{eo-t2v} = -\frac{1}{B}\sum_{i=1}^{B}\log\frac{{\rm exp}(S_{avg}(\mathbf{t}_{i},\mathbf{E}_{ik}))}{\sum_{j}^{B}{\rm exp}(S_{max}(\mathbf{t}_{i},\mathbf{E}_{jk}))},
        \end{aligned}
	\label{eq:losse2}
\end{equation}
where $S_{max}(\mathbf{t}_{i},\mathbf{E}_{ik})={\rm max}(\{S(\mathbf{t}_{i},\mathbf{E}_{ik})\}_{k=1}^{K})$ and $S_{avg}(\mathbf{t}_{i},\mathbf{E}_{ik})={\rm avg}(\{S(\mathbf{t}_{i},\mathbf{E}_{ik})\}_{k=1}^{K})$. 

The first loss treats all other events in the mini-batch as negatives, and the second loss further encourages the similarity of in-video event-text pairs to be higher than those of hard negative pairs from other videos. 
$\mathcal{L}_{e-t2v}=\mathcal{L}_{ei-t2v}+\mathcal{L}_{eo-t2v}$ not only meticulously distinguishes the correlations between events and texts, but also expands the number of negatives for contrastive learning~\cite{li2021align}.
Similarly, we can get $\mathcal{L}_{e-v2t}$ by exchanging two modalities. Finally, $\mathcal{L}_{e}=\mathcal{L}_{e-t2v}+\mathcal{L}_{e-v2t}$.

\subsubsection{Event Relations Revised Video-Text Alignment}
\label{sec:video}
In addition to the event-text learning, in the video-level branch, we aggregate all frame features to align with the text in a global manner.
Specifically, following~\cite{luo2022clip4clip,rao2021dynamicvit}, we apply a temporal transformer to model sequential relationships among frames and aggregate them to obtain the global video representation $\mathbf{v} \in \mathbb{R}^{d}$ with weighted pooling.

Then, the video-text similarity $\mathcal{S}_{v} = S(\mathbf{t}, \mathbf{v})$ can be computed with cosine similarity. For video-text alignment, the commonly used symmetric info-NCE loss is defined as:
\begin{equation}
\begin{aligned}
	\hat{\mathcal{L}_{g}} = -\frac{1}{B}\sum_{i=1}^{B} \big[\log\frac{{\rm exp}(S(\mathbf{t}_{i}, \mathbf{v}_{i}))}{\sum_{j}^{B}{\rm exp}(S(\mathbf{t}_{i}, \mathbf{v}_{j}))} \\
 + \log\frac{{\rm exp}(S(\mathbf{t}_{i}, \mathbf{v}_{i}))}{\sum_{j}^{B}{\rm exp}(S(\mathbf{t}_{j}, \mathbf{v}_{i}))} 
 \big].
 \end{aligned}
 \label{eq:nce}
\end{equation}

However, Eq. \ref{eq:nce} adopts a binary relevance assumption for video-text pairs (i.e., either fully relevant or irrelevant with hard 1/0 labels).
It demonstrates limited applicability in MeVTR where even positive pairs exhibit partial relevance (weak correlation).
We experimentally find that event-text alignment is significantly superior to video-text, so we leverage the event-text relations to revise the video-text learning objective, fitting the fuzzy relations in MeVTR.

Specifically, inspired by knowledge calibration~\cite{li2021align}, the event-text relation is employed as a teacher to generate the revised target:
$S_{r}(\mathbf{t}_{i},\mathbf{v}_{j})={\rm avg}(\{S(\mathbf{t}_{i},\mathbf{E}_{jk})\}_{k=1}^{K})$.
We then apply softmax normalization along the video dimension with a temperature of 1 to convert the video-text similarity $S(\mathbf{t}_{i},\mathbf{v}_{j})$ and event-revised similarity $S_{r}(\mathbf{t}_{i},\mathbf{v}_{j})$ into probability distributions $P(\mathbf{t}_{i},\mathbf{v}_{j})$ and $P_r(\mathbf{t}_{i},\mathbf{v}_{j})$, respectively.
The event-revised alignment loss is formulated as the cross-entropy~\cite{crossentropy} between the revised target distribution and the video-text prediction distribution:
\begin{equation}
    \mathcal{L}_{r} = -\frac{1}{B}\sum_{i,j}
    {\rm sg}\left(P_{r}(\mathbf{t}_{i},\mathbf{v}_{j})\right)
    \log P(\mathbf{t}_{i},\mathbf{v}_{j}),
\end{equation}
where ${\rm sg}(\cdot)$ denotes the stop-gradient operation applied to the teacher distribution.

Besides, all labeled texts of a video are orderly concatenated to form a paragraph $t_{i}^{g}$, the feature representation of which is derived using the same text encoder. 
Instead of aligning with individual text sentences, the global video features are aligned with the paragraph representation, adjusting $\hat{\mathcal{L}_{g}}\Rightarrow \mathcal{L}_{g}$:
\begin{equation}
\begin{aligned}
	\mathcal{L}_{g} = -\frac{1}{B}\sum_{i=1}^{B} \big[\log\frac{{\rm exp}(S(\mathbf{t}^{g}_{i}, \mathbf{v}_{i}))}{\sum_{j}^{B}{\rm exp}(S(\mathbf{t}^{g}_{i}, \mathbf{v}_{j}))} \\
 + \log\frac{{\rm exp}(S(\mathbf{t}^{g}_{i}, \mathbf{v}_{i}))}{\sum_{j}^{B}{\rm exp}(S(\mathbf{t}^{g}_{j}, \mathbf{v}_{i}))} 
 \big].
 \end{aligned}
 \label{eq:nce_new}
\end{equation}
Finally, the model is trained with the following overall loss:
\begin{equation}
    \mathcal{L} = \mathcal{L}_{g}+\mathcal{L}_{e}+\lambda\mathcal{L}_{r},
	\label{eq:overall-loss}
\end{equation}
where $\lambda$ is the loss balance hyper-parameter.

\subsection{Inference Optimization}
\label{sec:inference}
During inference, given video $\mathcal{V}$ and text $\mathcal{T}$, we first extract event representations $\{\mathbf{E}_{k}\}_{k=1}^{K}$, video representation $\mathbf{v}$, and text feature $\mathbf{t}$,
and then calculate event-text similarity as:
\begin{equation}
	\mathcal{S}_{e} = {\rm max}\{S(\mathbf{t},\mathbf{E}_{1}), ..., S(\mathbf{t},\mathbf{E}_{K})\}.
	\label{eq:se}
\end{equation}
The video-text similarity is computed as $\mathcal{S}_{v} = S(\mathbf{t}, \mathbf{v})$, and the overall similarity of video $\mathcal{V}$ and text $\mathcal{T}$ is computed as:
\begin{equation}
	\mathcal{S}(\mathcal{T}, \mathcal{V}) = \alpha\mathcal{S}_{e} + (1-\alpha)\mathcal{S}_{v},
	\label{eq:overall-sim}
\end{equation}
where $\alpha\in[0,1]$ is a hyper-parameter to balance the two similarities. 
Finally, we retrieve and rank the videos according to the overall similarity.

\section{Experiments}
\label{sec:exp}

To validate our method, we first build EvRep on two commonly used backbones and compare the results with previous approaches. We then analyze the impact of different matching and event division strategies, as well as efficiency and storage cost. Visualizations of the case studies demonstrate how our method functions. Finally, extensive ablation studies further elucidate the functionality of each proposed module.

\begin{table*}[t]
\centering
\caption{Performance comparison with state-of-the-art works on three datasets. `I3D' refers to using pre-extracted features of pre-trained models (e.g., ResNet~\cite{resnet}), `B32' and `L14' refer to using CLIP-B32 and CLIP-L14 as feature extractors. $\dagger$ indicates that the feature extractor is fine-tuned in an end-to-end manner; otherwise, it is frozen. \textcolor{gray}{UEM} \cite{11210135} is a cross-modal interaction method while others are two-tower architecture methods.}
\resizebox{1.0\textwidth}{!}{
\begin{tabular}{ccccccccccccccccc}
\toprule
\multirow{2}{*}{Backbones} & \multirow{2}{*}{Methods} & \multicolumn{5}{c}{Charades-STA} & \multicolumn{5}{c}{ActivityNet Captions} & \multicolumn{5}{c}{TVR} \\
&&R@1&R@5&R@10&R@100&SumR&R@1&R@5&R@10&R@100&SumR&R@1& R@5& R@10  & R@100 & SumR  \\ \midrule
\multirow{12}{*}{I3D} & MS-SL~\cite{prvr} &  1.8 &7.1  &11.8 &47.7 &68.4&7.1	&22.5&	34.7&	75.8&	140.1&13.5&	32.1&	43.4&	83.4&	172.4\\
&LH~\cite{fang2024linguistic} & 2.1&7.5&12.9&50.1&72.7& 7.4&23.5&35.8&75.8&142.4& 13.2&33.2&44.4&85.5&176.3\\
&JSG~\cite{chen2023jsg}   & 2.4&7.7 &12.8 &49.8 &72.7&   6.8	&22.7	&34.8&	76.1&	140.5&-&-&-&-&-\\
&PEAN~\cite{jiang2023pean} &2.7 &8.1 &13.5 &50.3 &74.7&7.4	&23.0	&35.5	&75.9	&141.8&13.5&	32.8&	44.1&	83.9&	174.2\\
&GMMFormer~\cite{wang2024gmmformer} &2.1 &7.8 &12.5 &50.6 &72.9&8.3	&24.9	&36.7	&76.1	&146.0&13.9	&33.3&	44.5&	84.9&	176.6\\
&DL-DKD~\cite{dong2023dl-dkd} &-&-&-&-&- &8.0	&25.0	&37.5 &77.1	&147.6&14.4	&34.9	&45.8&	84.9	&179.9 \\
& ARL~\cite{cho2025ambiguity} &-&-&-&-&-&8.3&24.6&37.4&78.0&148.3&15.6&36.3&47.7&86.3&185.9\\
&HLFormer~\cite{li2025enhancing}&2.6&8.5&13.7&{\bf 54.0}&78.7&8.7&{\bf 27.1}&40.1&79.0&154.9&15.7&37.1&{\bf 48.5}&86.4&187.7\\
&Prototypes \cite{prototypes} &-&-&-&-&-&7.9&24.9&37.2&77.3&147.4&15.4&35.9&47.5&86.4&185.1\\
&MVT-RG \cite{11249718}&{\bf 2.9}&8.5&{\bf 14.5}&52.7&78.6&8.4&26.7&40.1&78.2&153.4&-&-&-&-&-\\
&{UEM \cite{11210135}}&\textcolor{gray}{-}&\textcolor{gray}{-}&\textcolor{gray}{-}&\textcolor{gray}{-}&\textcolor{gray}{-}&\textcolor{gray}{11.8}&\textcolor{gray}{32.0}&\textcolor{gray}{45.2}&\textcolor{gray}{82.2}&\textcolor{gray}{171.2}&\textcolor{gray}{24.4}&\textcolor{gray}{49.2}&\textcolor{gray}{60.5}&\textcolor{gray}{91.3}&\textcolor{gray}{225.4}\\
\rowcolor{gray!30}&{\bf EvRep (I3D)} &2.6 &{\bf8.6} &13.9 &53.9 &{\bf79.0}&{\bf9.0}	&27.0&{\bf40.6}&{\bf79.7}	&{\bf156.4}&{\bf16.1}&	{\bf37.4}&	48.2&	{\bf87.0}&	{\bf188.7}\\
\hline
\multirow{9}{*}{B32}&MS-SL ~\cite{prvr} & 1.2& 4.4 &7.6 &41.5&54.7&11.7&	31.2&	43.5&	81.7&	168.1&17.5&	39.5	&51.3	&88.3	&196.6 \\
& MS-SL++~\cite{chen2025prvr}&1.5&5.2&9.3&39.2&55.2&12.7&33.1&46.0&82.1&173.9&23.4&47.2&58.3&90.1&219.0\\
&AMDNet \cite{11086387}&-&-&-&-&-&12.3&32.5&45.9&82.1&172.8&19.7&42.4&54.1&88.9&205.1\\
&GMMFormer$\dagger$~\cite{wang2024gmmformer}&2.2&7.5&11.9&52.0&73.6&17.0&38.1&52.4&83.9&191.4&22.8&47.2&58.5&88.1&216.6 \\
&CLIP4clip$\dagger$~\cite{luo2022clip4clip} &1.8&7.0&10.3&41.9&60.9&15.1&	36.6&	49.3&	83.5&	184.5&17.5	&37.9&	48.3&	86.2	&189.8 \\
&CenterCLIP$\dagger$~\cite{zhao2022centerclip} &1.9&6.6&10.6&43.6&62.8&15.2&	36.8&	49.3&	83.6&	184.8&16.2	&34.6	&44.8	&83.4	&178.9 \\
&QASIR$\dagger$~\cite{qasir} &1.9&5.8&10.1&40.0&57.8&14.1&	32.9&	44.5&	79.9&	171.4&19.0&	39.9&	50.4&	87.2&	196.5 \\
&X-Pool$\dagger$~\cite{gorti2022x} &2.3&7.7&12.8&51.6&74.4&17.1&39.7&52.7&84.8&194.3&24.6&48.7&59.1&89.5&221.9\\
&MeVTR$\dagger$~\cite{zhang2023mevtr} &2.0&7.6&12.7&-&-&16.2&	36.5&	49.9&	85.1&	187.6&21.1&	43.3&	54.5&	88.8&207.7 \\
\rowcolor{gray!30}&{\bf EvRep$\dagger$ (B32)} &{\bf2.7}&{\bf8.6}&{\bf14.0}&{\bf53.8}&{\bf79.1}&{\bf18.2}&	{\bf40.3}&	{\bf53.7}&	{\bf86.1}&	{\bf198.3}&{\bf25.3}&	{\bf49.2}&	{\bf60.5}&	{\bf91.7}&	{\bf226.7}\\
\hline
\multirow{5}{*}{L14}&QASIR~\cite{qasir}&{\bf 3.0}&11.2&17.4&{\bf 55.7}&87.2&{\bf 18.9}&{\bf 41.0}&53.2&84.8&{\bf 197.9}&23.6&47.0&56.5&89.0&216.1\\
&MS-SL~\cite{chen2025prvr}&1.7&7.1&12.0&54.4&75.2&14.6&37.1&50.2&84.4&186.3&30.8&57.1&67.1&93.3&248.2\\
&GMMFormer~\cite{wang2024gmmformer}&2.1&7.8&12.5&50.6&72.9&15.0&37.6&50.3&83.9&186.9&29.4&56.8&65.5&93.3&243.2\\
&Prototypes \cite{prototypes}&-&-&-&-&-&16.0&38.8&52.4&85.1&192.3&{\bf 34.7}&{\bf 60.0}&70.1&{\bf 94.4}&{\bf 259.2} \\
\rowcolor{gray!30}&{\bf EvRep (L14)}&2.9&{\bf 11.5}&{\bf 17.7}&55.2&{\bf 87.4}&17.2&39.6&{\bf 54.5}&{\bf 85.6}&196.9&32.4&59.2&{\bf 70.6}&91.5&253.7\\
\hline
\end{tabular}
}
\label{tab:sota}
\end{table*}

\begin{table}[t]
\centering
\caption{Building EvRep with various video-text matching methods on the ActivityNet dataset. EvRep consistently improves them and can achieve comparable results using a simple matching method such as average pooling (Avg).}
\begin{tabular}{lccccc}
\toprule
Methods& R@1 & R@5 & R@10 & R@100 & SumR \\ 
\midrule
WTI~\cite{drl} &16.2&38.5&52.3&85.9&192.9 \\
\quad + {\bf EvRep} &18.7&41.5&51.9&87.6&{\bf199.7}\\ \midrule
X-Pool~\cite{gorti2022x} &17.1&39.7&52.7&84.8&194.3\\
\quad + {\bf EvRep}&18.6&41.7&54.4&85.6&	{\bf200.3}\\ \midrule
X-CLIP~\cite{xclip} &17.2&38.8&52.1&84.9&193.0\\
\quad + {\bf EvRep} &18.4&41.3&54.0&85.2&	{\bf198.9}\\ \midrule
Avg &16.6&37.6&50.3&84.8&189.3\\
\quad + {\bf EvRep}  &18.2&40.3&53.7&86.1&{\bf198.3}\\ 
\bottomrule
\end{tabular}
\label{tab:baseline}
\end{table}

\begin{figure}[t]
\centering
\includegraphics[width=0.99\columnwidth]{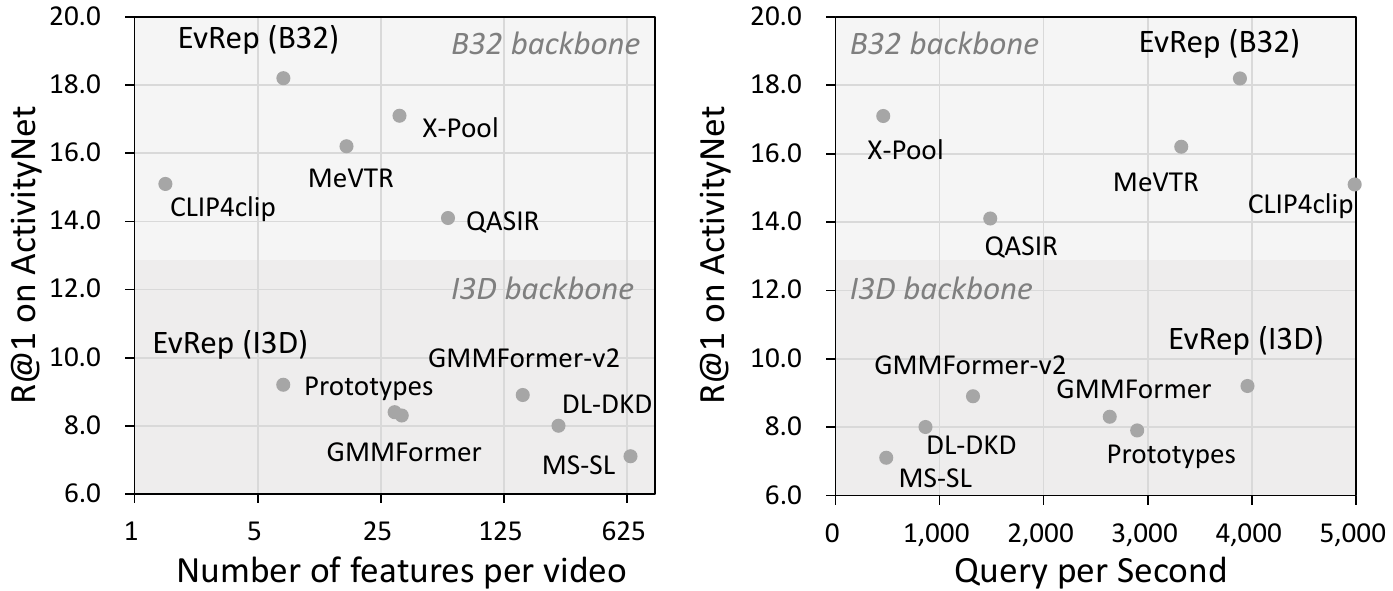} 
\caption{Comparison between our EvRep and previous methods in terms of storage overhead and retrieval efficiency. To be closer to practice, visual features are pre-extracted offline. 
We measure the number of stored features per video and the retrieval throughput for the online retrieval.
}
\label{fig:overhead}
\end{figure}

\subsection{Experimental Setting}
\label{sec:exp_setting}
\textbf{Datasets and Metrics.}
Following previous works\cite{zhang2023mevtr,prvr}, we perform experiments on three standard multi-event benchmarks of Charades-STA~\cite{gao2017tall}, ActivityNet Captions~\cite{krishna2017dense} and TV show Retrieval (TVR)~\cite{lei2020tvr}. These datasets vary in moment duration, content, and text annotations, providing a comprehensive evaluation of our methods.
We evaluate the performance of our approach by reporting rank-based metrics, namely R@K (K=1,5,10,100). R@K is the fraction of queries that correctly retrieve desired items in the top K of the ranking list. For overall comparisons, we report the sum of all recalls (SumR). More details can be found in the Appendix.

\textbf{Implementation Details.}
We implement EvRep with two commonly used backbones.
For the I3D backbone, following~\cite{prvr,wang2024gmmformer}, we utilize the pre-extracted visual and sentence features provided by \cite{lei2020tvr}, \cite{mun2020localglobalvideotextinteractionstemporal}, \cite{zhang2020hierarchicalmultimodalencodermoment}. We apply the clip-level feature used in~\cite{wang2024gmmformer} as the input of our video-text branch, and both triplet ranking loss and info-NCE loss are used following~\cite{prvr}. 
For B32 and L14 backbones, following~\cite{zhang2023mevtr,prototypes}, we uniformly sample 32 frames from each video for end-to-end training and sample frames at 3 fps from each video for the frozen backbone on all datasets.
The CLIP image encoder and text encoder are used as $\phi$ and $\psi$. Unless specified, ablations are conducted on ActivityNet Captions with CLIP-B32. Further details are provided in the Appendix.

\subsection{Main Results}
\label{sec:mian_result}

\begin{figure*}[t]
\centering
\includegraphics[width=0.99\textwidth]{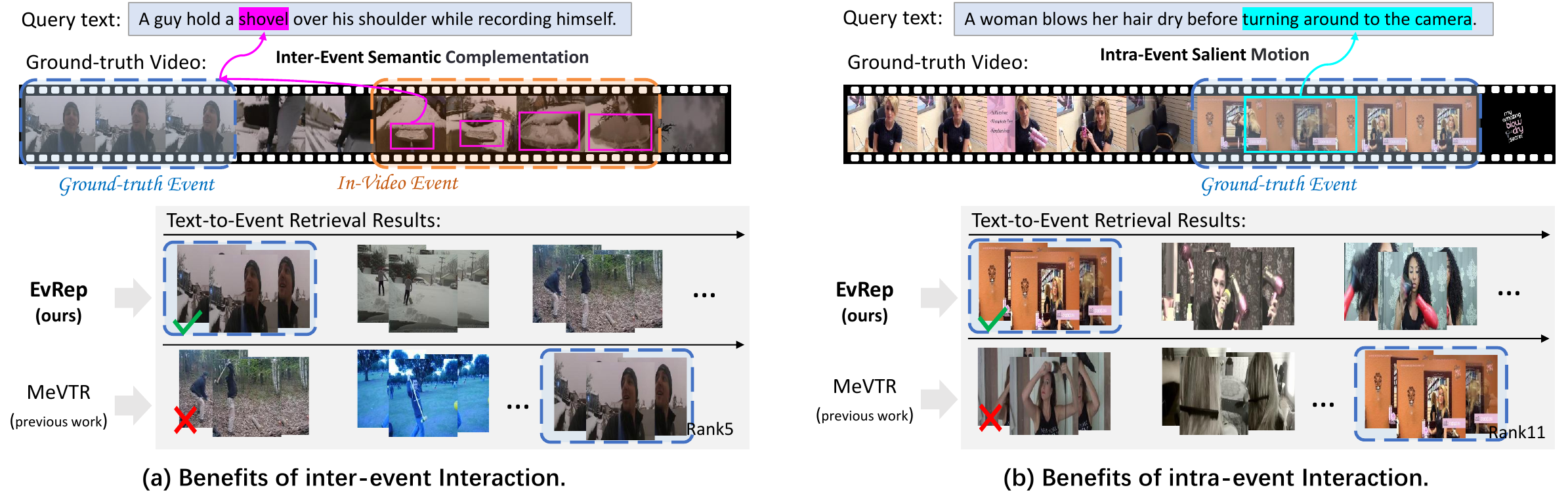} 
\caption{Visualization of the text-to-event retrieval results.
\textit{(a) Gains from Inter-event interaction.} Our model can perform inter-event semantic complementation thanks to the inter-event interaction, i.e., by complementing the ground-truth event with the salient semantic cue (\textit{shovel}) from the in-video event, thereby enabling the correct retrieval of the ground-truth event.
\textit{(b) Gains from Intra-event interaction.} Sufficient intra-event interaction enables our model to better capture the salient motion (\textit{turning around}) within the event, rather than being limited to understanding a static scene.
} 
\label{fig:inter-intra-event}
\end{figure*}

\begin{table}[t]
\centering
\caption{Building EvRep with various event division methods on the ActivityNet dataset. Clustering$^{T}$~\cite{hou2024event} includes frame index as an additional feature to ensure consecutiveness within the event. EvRep demonstrates robustness to event division.}
\begin{tabular}{cccccc}
\toprule
Methods& R@1 & R@5 & R@10 & R@100 & SumR \\ \midrule
Even division~\cite{ma2024ea-vtr} &16.0&39.3&53.1&85.1&193.4 \\
K-Medoids~\cite{9780470316801} &18.4&41.5&54.0&85.4&{\bf199.3} \\
Clustering$^{T}$~\cite{hou2024event} &18.1&40.8&53.6&85.7&198.2 \\
Contrastive kernel~\cite{jang2023knowing}  &17.8&40.2&53.8&86.2&198.0 \\
Lightweight division &18.2&40.3&53.7&86.1&198.3 \\
\bottomrule
\end{tabular}
\label{tab:split_method}
\end{table}

\textbf{Comparison with SOTA.}
Firstly, to validate the effectiveness of our method, we conduct experiments with two commonly used backbones, namely I3D and CLIP-B32/L14. 
Table \ref{tab:sota} reports the performance comparison with state-of-the-art works on Charades-STA, ActivityNet Captions and TVR datasets. 
For the I3D backbone, we compare with methods that use pre-extracted features as input, such as MS-SL~\cite{prvr}, GMMFormer~\cite{wang2024gmmformer}, and ARL~\cite{cho2025ambiguity}. 
Note that UEM \cite{11210135} is a cross-modal interaction method that grounds events via textual cues, while others are two-tower architecture methods that encode visual and textual modalities separately.
For the B32 backbone, we compare with methods built on CLIP-B32 (e.g., MeVTR~\cite{zhang2023mevtr} and QASIR~\cite{qasir}) and robust VTR approaches focusing on the scenario where text is semantically similar to sub-segments of video (e.g., X-Pool~\cite{gorti2022x}).
The results show that EvRep achieves competitive performance on both I3D and CLIP-B32/L14 backbones across three datasets.
Moreover, our method exhibits a more pronounced advantage under the end-to-end fine-tuning setting compared to the frozen-backbone alternative. This stems from our comprehensive alignment signals, which can more thoroughly optimize the low-level features when the encoders are unfrozen.
Finally, compared with MeVTR~\cite{zhang2023mevtr}, which is the most comparable method that uses clustering to divide videos into several events, we outperform it by a significant margin.

\begin{figure}[t]
\centering
\includegraphics[width=0.95\columnwidth]{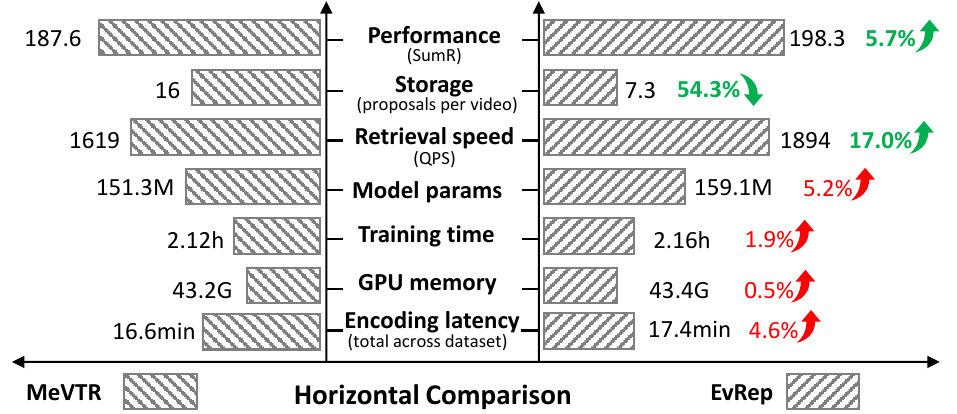} 
\caption{Model complexity comparison between MeVTR and our EvRep, conducted on 4 A40 GPUs with ActivityNet dataset. Green arrows denote the improvements we obtain, while red arrows indicate the trade-offs we incur.}
\label{fig:complex}
\end{figure}

\begin{figure*}[t]
\centering
\includegraphics[width=0.9\textwidth]{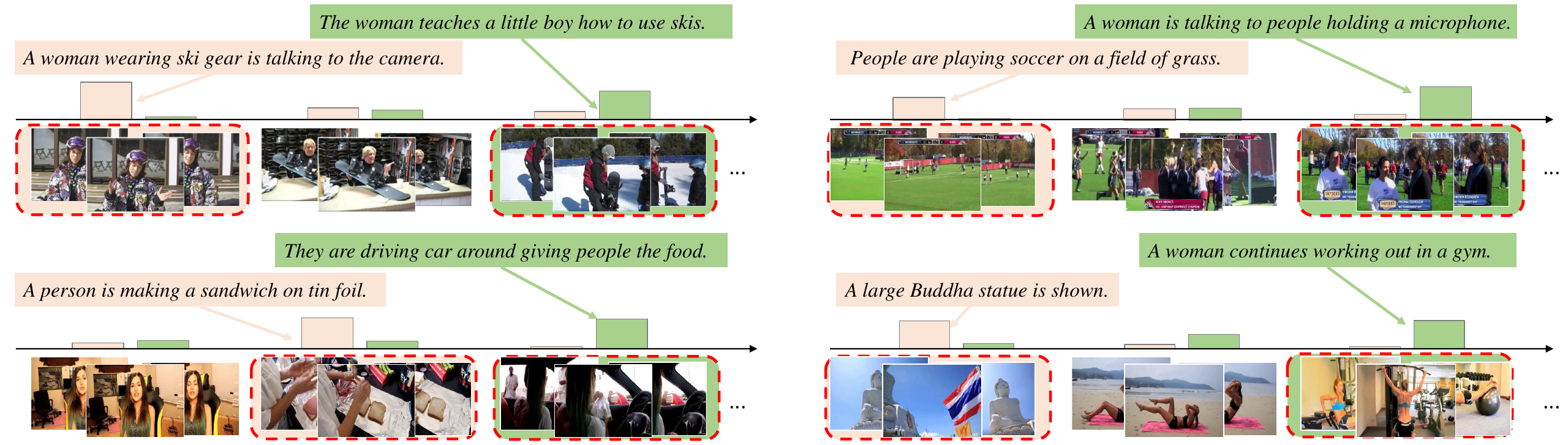} 
\caption{Visualizations of event division and event-text matching on the ActivityNet Captions dataset. We show the major frames of three key events represented by EvRep. For each displayed event above, the bar plot depicts its similarity scores with diverse query texts. Semantically coherent frames are divided into the same event, and texts can accurately match the relevant events with high similarities. More examples are presented in the Appendix.}
\label{fig:visual1}
\end{figure*}

\begin{figure}[t]
\centering
\includegraphics[width=\linewidth]{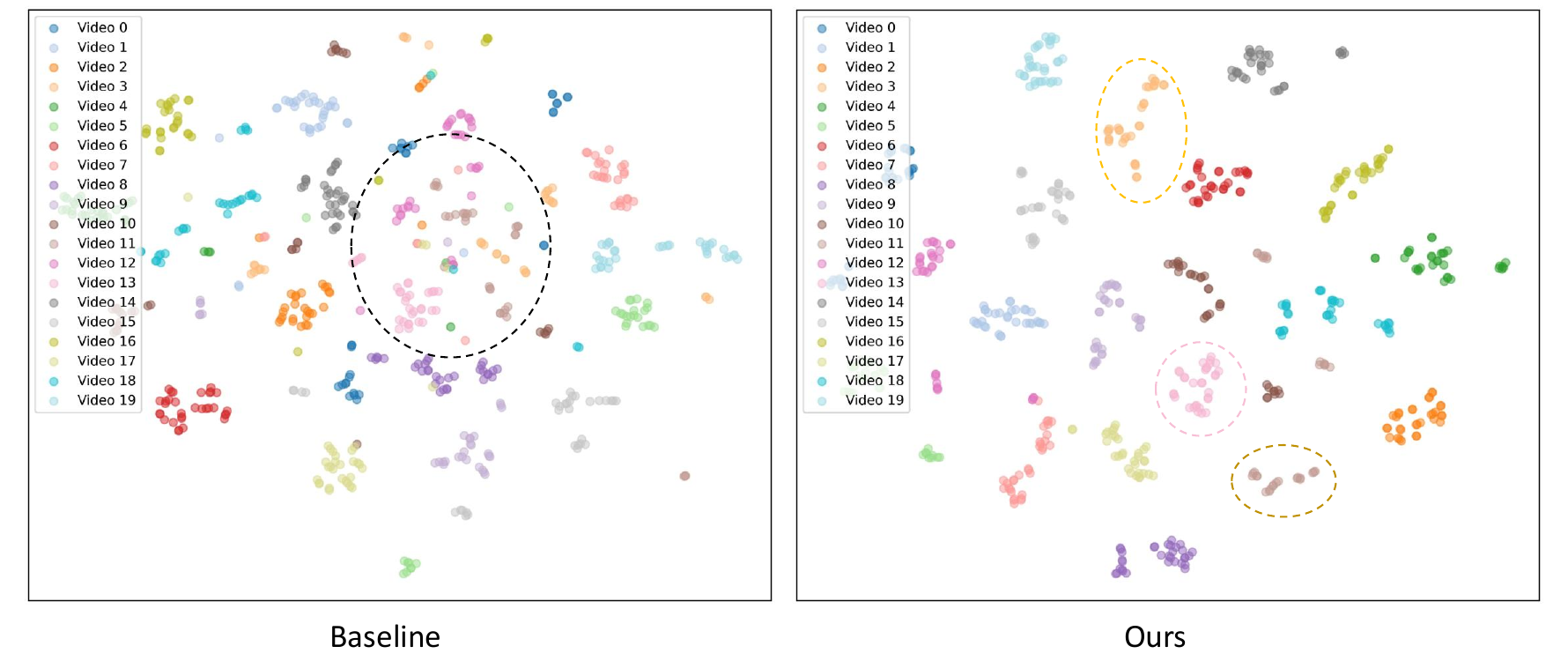}
\caption{
t-SNE visualizations of frame features. The frame representations of the baseline (first row of Table \ref{tab:alation2}) are more scattered (left), while ours exhibit more compact and distinct event clusters (right). Dashed ellipses highlight representative clusters for comparison.
}
\label{fig:visual2}
\end{figure}

\textbf{Varying Event-Text Matching Method.}
Next, we replace the average-pooling matching method used in event-text alignment (Sec. \ref{sec:event-text similarity}) with various VTR matching methods~\cite{gorti2022x,drl,xclip}, and compare with baselines that do not employ our event-driven modeling.
As shown in Table \ref{tab:baseline},
EvRep is extensible and can be flexibly built with different matching methods, improving their performance in MeVTR. 
Notably, compared with using more sophisticated matching methods like WTI~\cite{drl} and X-CLIP~\cite{xclip}, EvRep can achieve comparable results with a simple average-pooling matching method (Avg).
This indicates that: (1) Performance gains stem from our methodology rather than advanced matching techniques. (2) Our event representations are internally compact, thus the semantics can be summarized well through a basic average-pooling operation. 
We further visualize this in Fig. \ref{fig:visual2}.

\textbf{Varying Event Division Method.}
In Table \ref{tab:split_method}, we validate EvRep's robustness to event division methods~\cite{jang2023knowing,ma2024ea-vtr,hou2024event} (details in Sec. \ref{sec:event-aware-learning}). 
Even with a basic method~\cite{ma2024ea-vtr} that evenly divides videos without any semantic consideration, EvRep obtains decent results, reflecting the event salient semantic mining capability of our method.  
It is compatible with different division methods and can be further improved as more advanced division methods are developed.
Interestingly, we find that index-agnostic clustering~\cite{9780470316801} outperforms index-aware one~\cite{hou2024event}. 
We attribute this observation to two possible reasons. First, index-agnostic clustering can group temporally discontinuous but semantically related frames. Second, enforcing temporal consecutiveness may incorporate noisy frames into events, as illustrated in the Appendix.

\textbf{Efficiency and Storage.} 
We present a comparison with previous methods in terms of retrieval efficiency and storage overhead in Fig. \ref{fig:overhead}. 
Storage overhead is measured by the number of proposals per video, which need to be stored to calculate similarity with query text. 
Retrieval efficiency is measured by  the number of queries processed per second.
EvRep achieves 5.7\% performance improvement with 17.0\% faster retrieval speed than MeVTR, the most comparable method to our approach.
Besides, we perform model complexity analyses comparing both inference and training phases with MeVTR in Fig. \ref{fig:complex}. EvRep introduces 5.2\% additional parameters and 1.9\% additional training time, and maintains comparable GPU memory usage thanks to a few proposals.

\subsection{Visualizations}
\label{sec:visualization}
To thoroughly validate our method, we conduct comprehensive visualization analyses.
First, we visualize the text-to-event retrieval results of our EvRep and compare them with previous work. 
As shown in Fig. \ref{fig:inter-intra-event} (a), the “\textit{shovel}” is not prominent in the ground-truth event, making the ground-truth event difficult to retrieve using the query text.
EvRep can supplement it with prominent semantics from the in-video event through the inter-event interaction, thus making it correctly recalled. 
Besides, intra-event interaction enables EvRep to exploit temporal variations within the event, thereby capturing the salient motion (\textit{turning around}) in adjacent frames, as shown in Fig. \ref{fig:inter-intra-event} (b).

In addition, as shown in Fig. \ref{fig:visual1}, we present four samples to illustrate the quality of event division and event-text matching. 
It can be observed that: (1) Semantically coherent frames are divided into the same event, which can be analogous to a short trimmed video. 
(2) Our model accurately matches diverse textual queries to their corresponding events, demonstrating the crucial capability for untrimmed video retrieval.

Finally, as shown in Fig. \ref{fig:visual2}, we randomly sample several videos, extract the frame features from the models' last layer, and visualize them using t-SNE. The baseline corresponds to the model configuration in the first row of Table \ref{tab:alation2}, without our proposed event-driven modeling. For clearer comparison, we highlight representative event clusters with dashed ellipses. Compared with the baseline, EvRep produces more compact event clusters with clearer inter-event separation and fewer scattered outliers, as illustrated by the highlighted regions. 

\begin{table}[t]
\centering
\caption{Isolated ablations of specific modules on ActivityNet dataset. We ablate by replacing our EDI with other alternatives and removing specific modules.
The individual results of video-text and event-text matching, as well as overall performance, are reported for deeper insight into each module.
}
\resizebox{0.99\columnwidth}{!}{
\begin{tabular}{ccccccc}
\toprule
\multirow{2}{*}{Methods} & \multicolumn{2}{c}{Event-text} & \multicolumn{2}{c}{Video-text} &  \multicolumn{2}{c}{Overall}    \\
  & R@1 & SumR & R@1 & SumR & R@1 & SumR \\ \midrule
EDI $\rightarrow$ vanilla trans &16.3&193.7&16.5&189.6&17.0&194.5 \\
EDI $\rightarrow$ event trans & 16.2&193.2& 16.7&189.9 &16.7 & 193.7 \\
EDI $\rightarrow$ event type trans & 17.0&196.2&16.8 &191.0&17.5 &196.4  \\
w/o bridge tokens &17.0&195.3&16.1&189.7&17.6&196.7 \\
w/o event objective $L_{e}$ &16.7&193.8&16.1&190.1&16.9&194.9 \\
w/o revised objective $L_{r}$ & {\bf17.9}&195.9&15.8&187.7&17.3&196.7\\
\rowcolor{gray!30}{\bf EvRep} &17.7&{\bf 196.2}&{\bf 16.8}&{\bf 191.5}&{\bf 18.2}&{\bf 198.3} \\
\hline
\end{tabular}
}
\label{tab:alation1}
\end{table}

\subsection{Ablation Study}
\textbf{Main Modules.}
We perform isolated and combined ablation studies on core modules to validate their effectiveness and synergy, as shown in Table \ref{tab:alation1} and Table \ref{tab:alation2}, respectively.
Table \ref{tab:alation1} replaces our EDI with three alternative implementations:
\textit{Vanilla trans} denotes a vanilla transformer that matches the parameter count of EDI, 
\textit{Event trans} reshapes event features and models them individually using a transformer, 
and \textit{Event type trans} incorporates event type embeddings into frame features for event differentiation~\cite{gabeur2020multi}.
Our EDI achieves consistent superiority across all metrics.
Besides, it shows that our bridge tokens and the two alignment objectives contribute to the performance significantly.
Table \ref{tab:alation2} shows that the event-revised objective $L_{r}$ yields a moderate improvement when the event-text is ablated (row 3). 
However, when EDI and $L_{e}$ substantially enhance event-text alignment accuracy, $L_{r}$ can greatly boost video-text alignment, because $L_{r}$ uses the event-text relations as the teacher to guide video-text alignment.

\begin{table}[t]
\centering
\caption{Combined ablations of core modules for synergy validation. `\checkmark' indicates retention (otherwise, removal) of a module.}
\resizebox{0.99\columnwidth}{!}{
\begin{tabular}{ccccccccc}
\toprule
 \multicolumn{2}{c}{Event-level} & \multicolumn{1}{c}{Video-level} & \multicolumn{2}{c}{Event-Text} & \multicolumn{2}{c}{Video-Text} &  \multicolumn{2}{c}{Overall}    \\
EDI  & $L_{e}$  &$L_{r}$ &  R@1 & SumR & R@1 & SumR & R@1 & SumR \\ \midrule
 &&&16.0&186.9&15.1&184.4&16.1&187.5 \\
&&\checkmark&16.5&188.1&16.0&187.9&16.6&188.9 \\ 
 \checkmark&&& 17.1&193.5&15.9&187.6&17.1&194.4 \\
 &\checkmark&&16.7&192.6&15.9&187.3&17.4&194.2 \\
  \checkmark&\checkmark&&{\bf17.9}&195.9&15.8&187.7&17.3&196.7 \\ 
\checkmark&\checkmark&\checkmark&17.7&{\bf 196.2}&{\bf 16.8}&{\bf 191.5}&{\bf 18.2}&{\bf 198.3} \\
\bottomrule
\end{tabular}
}
\label{tab:alation2}
\end{table}

\begin{figure}[t]
\centering
\includegraphics[width=0.99\columnwidth]{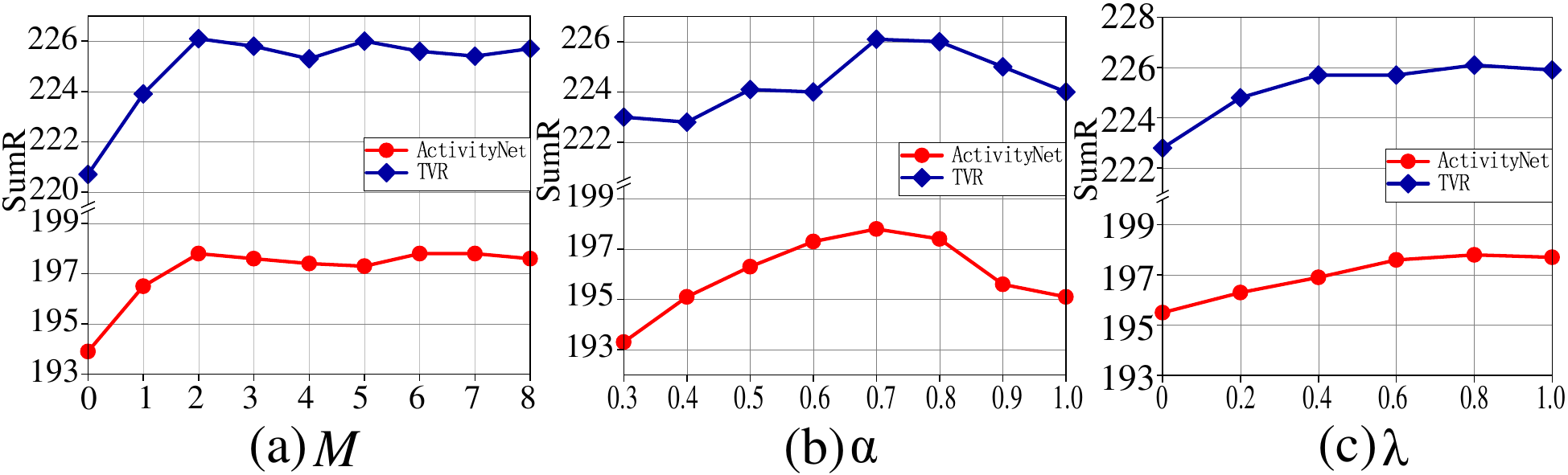} 
\caption{Effect of hyper-parameters. (a) The number of bridge tokens $M$ for Eq. \ref{eq:eaem3}. (b) The similarity balancing factor $\alpha$ for Eq. \ref{eq:overall-sim}. (c) The loss balancing parameter $\lambda$ for Eq. \ref{eq:overall-loss}.} 
\label{fig:balance}
\end{figure}

\textbf{Hyper-parameters.}
We show the impact of three critical parameters in Fig. \ref{fig:balance}. 
$M$, the number of bridge tokens for inter-event interaction, shows remarkable improvement when increased from 0. 
$\alpha$ , the similarity balancing factor, demonstrates that an appropriate combination of video-text and event-text correlation yields superior results.
$\lambda$, the loss balancing parameter, achieves optimal performance at 0.8. 
These three parameters exhibit largely consistent trends across datasets, indicating their relative robustness to variations in data distribution.

\section{Conclusion}
\label{sec:con}
In this paper, we identify two major limitations of previous MeVTR methods: excessive event proposals and insufficient inter- and intra-event interactions.
To this end, an Event-driven Representation (EvRep) learning framework is proposed. 
EvRep focuses on improving MeVTR through comprehensive event interaction modeling, hierarchical event relations learning and video-text alignment refinement, rather than constructing excessive proposals. 
It precisely enhances event representations with our tailored event-driven interaction and alignment modules.
Extensive experiments on three datasets and two backbones demonstrate our superiority in terms of performance and efficiency.

\bibliographystyle{IEEEtran}
\bibliography{IEEEabrv}

\section{Appendix}

In this section, we first provide the definition of CRAD (Sec. \ref{sec.crad}), followed by a detailed complexity analysis (Sec. \ref{sec.complex}) and an investigation into the impacts of different event division methods (Sec. \ref{sec.impacte}). Finally, we provide detailed descriptions of the datasets, evaluation metrics, and implementation details.




\subsection{Definition of CRAD}
\label{sec.crad}
The detailed definition of Cross-modal Representation Alignment Degree (CRAD) is illustrated in Fig. \ref{fig:crad}. 
It is defined in the cross-modal representation space as:
\begin{equation}
    CRAD = {\rm Average} (\sum_{{\rm all \ text}} \frac{d_{n}}{d_{g}}) \in (0,1],
\end{equation}
where $d_{n}$ denotes the distance between each query text and its nearest candidate proposal, and $d_{g}$ denotes the distance between each query text and its ground-truth proposal.
In this way, CRAD can measure the relative semantic distance between query text and its ground-truth proposal in the cross-modal representation space, using the nearest candidate proposal as a reference.

Introducing the nearest candidate proposal as the reference exhibits three advantages: 
(1) It can avoid the impact of scale differences of different models' representation spaces, compared with absolute distance.
(2) It can perceive the situation where the nearest proposal is a noise point. 
For example, when the nearest neighbor is an abnormally close noise point, the CRAD value will be low.
(3) It realizes normalization. If the nearest proposal is the ground-truth, i.e., $d_{n}=d_{g}$, the CRAD value is 1, representing effective alignment.

However, CRAD is not a complete measure of cross-modal discriminability. Under theoretically degenerate conditions, representation collapse or equidistant candidates may yield a CRAD value of 1, while coincident embeddings may result in an undefined $0/0$ ratio. We handle the latter by excluding zero-distance queries from CRAD computation and reporting their frequency separately. We further use rank-based retrieval performance to assess whether the learned representations remain discriminative. In our experiments, in the 512-dimensional representation space, neither the baseline methods nor EvRep exhibited systematic representation collapse or zero-distance cases. Therefore, CRAD remains an informative relative proximity diagnostic in our experimental setting, complemented by the rank-based retrieval results in Table~II.

\subsection{Complexity Analysis}
\label{sec.complex}
We present a quantitative comparison in terms of storage overhead and retrieval efficiency in Table \ref{tab:efficiency}, to complement the qualitative results illustrated in Fig. 4. 
Given that tabular formats are less visually intuitive than graphical representations, we prioritize the scatter plot in our main manuscript.

\renewcommand{\thefigure}{A}
\begin{figure}[t]
\centering
\includegraphics[width=0.99\columnwidth]{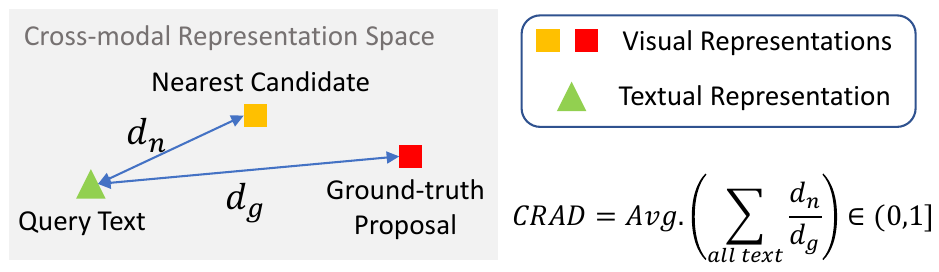} 
\caption{Definition of Cross-modal Representation Alignment Degree (CRAD). 
CRAD measures the relative distance between query text representation and its ground-truth proposal representation, using the nearest candidate as a reference. Higher values indicate superior alignment proximity.
}
\label{fig:crad}
\end{figure}

\renewcommand{\thetable}{A}
\begin{table*}[t]
\centering
\caption{Quantitative comparison with previous methods in terms of storage overhead and retrieval efficiency. QPS denotes the number of queries completed per second.
$\uparrow$ indicates larger is better, and $\downarrow$ indicates smaller is better.
We compare the number of features (proposals) generated by different methods for each video, which need to be stored to calculate similarity with query text.}
\resizebox{1.0\textwidth}{!}{
\begin{tabular}{c|c|cccc|cccc|cccc}
\toprule
\multirow{2}{*}{Backbones} & \multirow{2}{*}{Methods} & \multicolumn{4}{c|}{Charades-STA} & \multicolumn{4}{c|}{ActivityNet Captions} & \multicolumn{4}{c}{TVR} \\
&&R@1$\uparrow$&SumR$\uparrow$&QPS$\uparrow$&Storage$\downarrow$&R@1$\uparrow$&SumR$\uparrow$&QPS$\uparrow$&Storage$\downarrow$&R@1$\uparrow$&SumR$\uparrow$&QPS$\uparrow$&Storage$\downarrow$  \\ \midrule
\multirow{5}{*}{I3D}& MS-SL~\cite{prvr} & 1.8& 68.4&326&528+128&7.1&140.1&239&528+128&13.5&172.4&280&528+128\\
&GMMFormer~\cite{wang2024gmmformer} &2.1&72.9&2285&32+1&8.3&146.0&1285&32+1&13.9&176.6&1591&32+1
\\
&DL-DKD~\cite{dong2023dl-dkd} &-&-&-&-&8.0&147.6&422&128+128&14.4&179.9&682&128+128\\
&GMMFormer-v2~\cite{wang2024gmmformerv2}&2.5&78.2&849&128+32&8.9&154.9
&645&128+32&16.2&189.1&734&128+32
\\
&{\bf EvRep (I3D)} &2.6&79.0&3848&5.3+1&9.0&156.4&1930&6.8+1&16.1&188.7&2232&9.7+1 \\
\midrule
\multirow{5}{*}{B32}&CLIP4clip~\cite{luo2022clip4clip} &1.8&60.9&5500&1&15.1&184.5&3530&1&17.5&189.8&4933&1
 \\
&X-Pool~\cite{gorti2022x} &2.3&74.4&319&32&17.1&194.3&225&32&24.6&221.9&260&32 \\
&MeVTR~\cite{zhang2023mevtr} & 2.0&-&3512&16&16.2&187.6&1619&16&21.1&207.7&1854&16 \\
&QASIR~\cite{qasir} & 1.9&57.8&925&60.3&14.1&171.4&725&60.3&19.0&196.5&814&60.3
 \\
&{\bf EvRep (B32)} & 2.7&79.1&3529&4.4+1&18.2&198.3&1894&6.3+1&25.3&226.7&2194&7.4+1
\\
\bottomrule
\end{tabular}
}
\label{tab:efficiency}
\end{table*}

\renewcommand{\thefigure}{B}
\begin{figure*}[!h]
\centering
\includegraphics[width=0.9\textwidth]{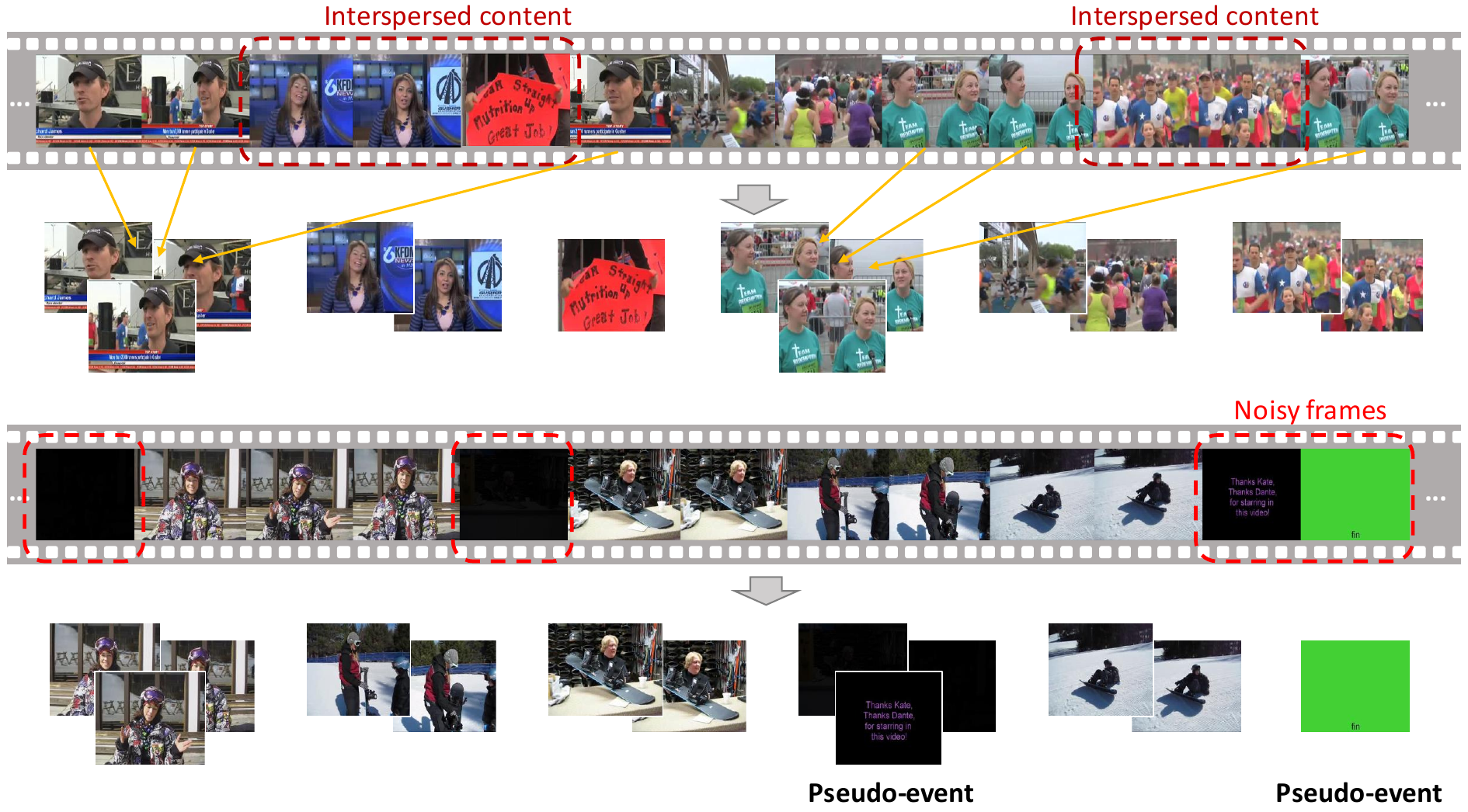} 
\caption{Two examples of index-agnostic division results.
In the top example, for interspersed content, the frames before and after can be identified as a single event to ensure completeness. In the bottom example, for the noisy frames, they are divided into pseudo-events, which will not impact the normal events. }
\label{fig:event_division}
\end{figure*}

In addition, our EvRep employs a dual-branch architecture comprising video-text and event-text. 
For large-scale retrieval, we can implement a two-stage process. 
First, we perform rapid candidate screening through video-text similarity matching using a nearest-neighbour search.
Subsequently, we perform refined re-ranking on the top candidates via our higher-precision event-text matching.
This demonstrates practical potential in large-scale retrieval scenarios.

\subsection{Impact of Event Division}
\label{sec.impacte}
In this section, we conduct a comprehensive analysis of the impact of event division on our approach. 

First, we provide detailed descriptions of various event division methods tested in Table 3:

\textbf{Even division.} The video is divided into several pieces of equal length, where each piece corresponds to an event. Although the partitioning results are often unsatisfactory, this method remains widely used due to its extreme simplicity~\cite{ma2024ea-vtr}, \cite{weng2024longvlm}, \cite{hannan2023rgnet}, \cite{zhang2023simple}.

\textbf{K-Medoids.} $K$ frame features are randomly selected as initial medoids. The remaining frames are clustered to their nearest medoids. Then, medoids are updated by swapping with non-medoid points that can reduce total within-cluster dissimilarity. These operations are repeated until convergence is achieved or the maximum number of iterations is reached. Frames within the cluster are treated as one event~\cite{zhang2023mevtr}.

\textbf{Clustering$^{T}$.} Using K-Medoids clustering, the video is divided into several clusters, each representing a distinct event. To ensure consecutiveness within each event, the temporal index is included as an additional feature~\cite{hou2024event}.

\textbf{Contrastive kernel.} We first compute self-similarities among frames, constructing a self-similarity matrix in $\mathbb{R}^{N\times N}$. Then, a $5\times 5$ contrastive kernel is employed to perform convolution along the diagonal of the matrix for computing event boundary scores following~\cite{jang2023knowing}. We treat the top-K scores as event boundaries.

Considering the aforementioned methods, except for K-Medoids, the events obtained by the other methods are continuous in time. Interestingly, our experiments show that index-agnostic clustering outperforms other index-aware methods in the MeVTR setting. As shown in Fig. \ref{fig:event_division} and Fig. \ref{fig:discontinue}, we attribute this observation to two possible factors based on our analysis of the samples:

(1) The video may depict a sequence of discontinuous events~\cite{zhang2023mevtr}, i.e., the events are not necessarily internally continuous in time.

(2) Ensuring consecutiveness can lead to the integration of noisy frames into events, e.g., blank and distorted frames.

Moreover, index-agnostic clustering performs well partly because MeVTR queries seldom involve temporal progression or causality, so the impact of losing temporal information is less apparent.
Meanwhile, clustering is computationally expensive. Our lightweight division method preserves temporal continuity while greatly reducing segmentation cost (linear complexity), achieving performance comparable to index-aware clustering.
Exploring the optimal adaptive event division is our future research direction. 

Finally, note that event division is orthogonal to the event-driven modeling approach proposed in the main paper. Accurately dividing videos into events and modeling events into comprehensive representations aligned with query text are two key steps to solve the MeVTR task.

\subsection{Event-Text Similarity}
We visualize the event-text similarity matrix during inference in Fig. \ref{fig:visual3}, where the hierarchical similarity relationships can be clearly observed. 
For each text, the relevant event can be distinctly identified with the highest similarity, and the similarities for in-video events are generally higher than those for out-of-video events. 
This confirms the effectiveness of our hierarchical event-text alignment.

\subsection{Datasets}
We conduct experiments on three standard MeVTR benchmarks of Charades-STA~\cite{gao2017tall}, ActivityNet Captions~\cite{krishna2017dense} and TV show Retrieval (TVR)~\cite{lei2020tvr}. 
\textbf{Charades-STA} contains 6,670 videos with 16,128 sentence descriptions. Each video has around 2.4 moments with corresponding sentence descriptions on average. We utilize the official data partition for model training and evaluation following~\cite{wang2024gmmformer}. \textbf{ActivityNet Captions} contains around 20K videos from Youtube. On average, each video has around 3.7 moments with corresponding sentence descriptions. We use the data partition used in~\cite{Zhang_2021}. \textbf{TVR} contains 21.8K videos collected from 6 TV shows. Each video is associated with 5 natural language sentences that describe a specific moment in the video. We utilize 17,435 videos with 87,175 moments for training and 2,179 videos with 10,895 moments for testing following~\cite{prvr}. 

\subsection{Metrics} Following~\cite{prvr}, we evaluate the performance of our approach by reporting rank-based metrics, namely R@K (K=1, 5, 10, 100). R@K represents the fraction of queries that correctly retrieve desired items in the top K of the ranking list. The performance is reported in percentage (\%). A higher R@K indicates better performance. For overall comparisons, we report the Sum of all Recalls (SumR) computed as below:
\begin{equation}
    {\rm SumR} = {\rm R@1}+{\rm R@5}+{\rm R@10}+{\rm R@100}.
	\label{eq:sumr}
\end{equation}

\renewcommand{\thefigure}{C}
\begin{figure}[t]
\centering
\includegraphics[width=0.95\columnwidth]{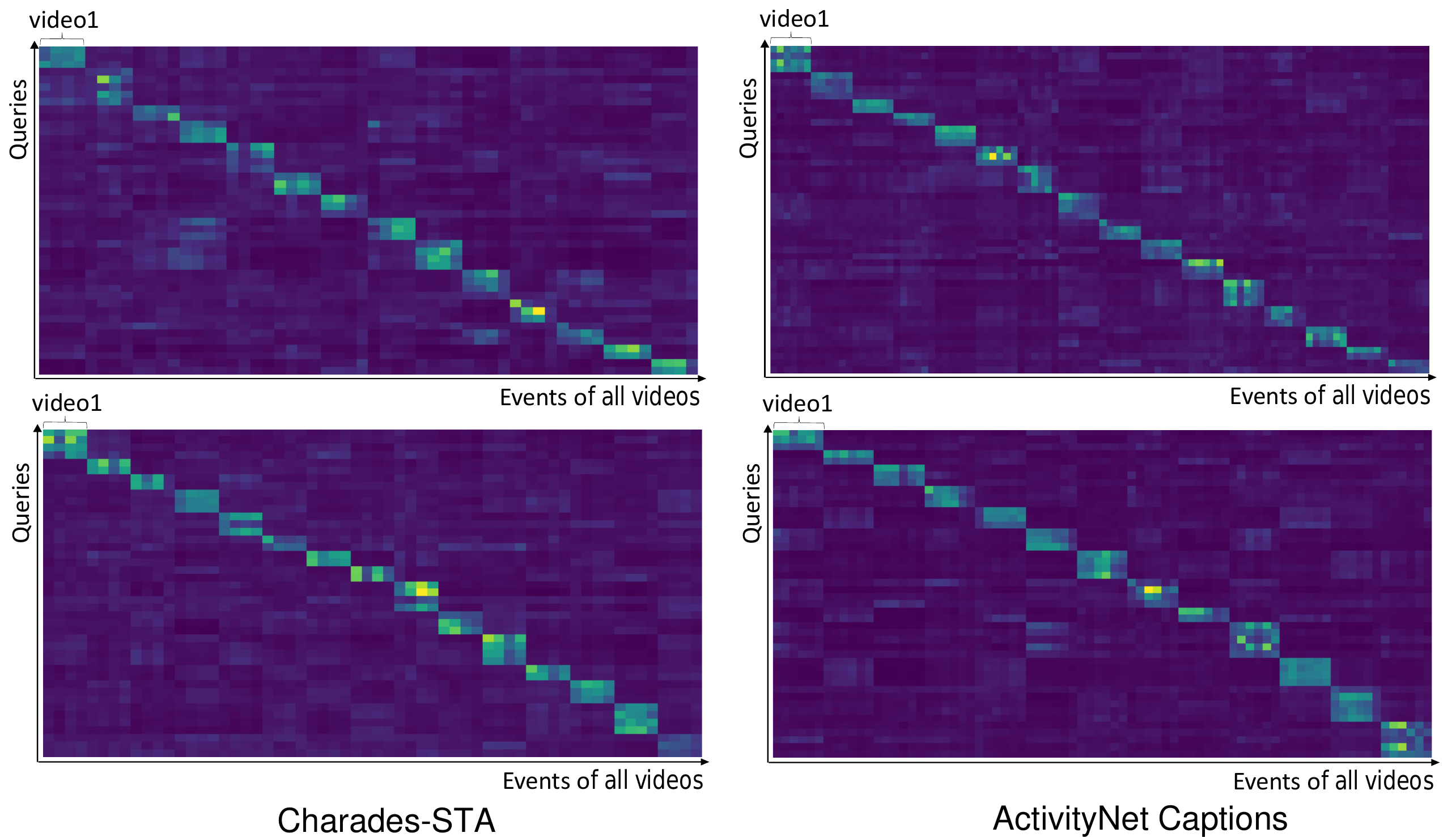} 
\caption{Visualization of four event-text similarity matrices.
The ground-truth is positioned on the diagonal.
Similarity matrices are highlighted along the diagonal, indicating that EvRep accurately retrieves the positive video.
For each text, the similarities with events from the ground-truth video are higher than with others, and the relevant event possesses the highest score. EvRep can hierarchically distinguish various event-text relations.}
\label{fig:visual3}
\end{figure}

\renewcommand{\thefigure}{D}
\begin{figure*}[t]
\centering
\includegraphics[width=0.9\textwidth]{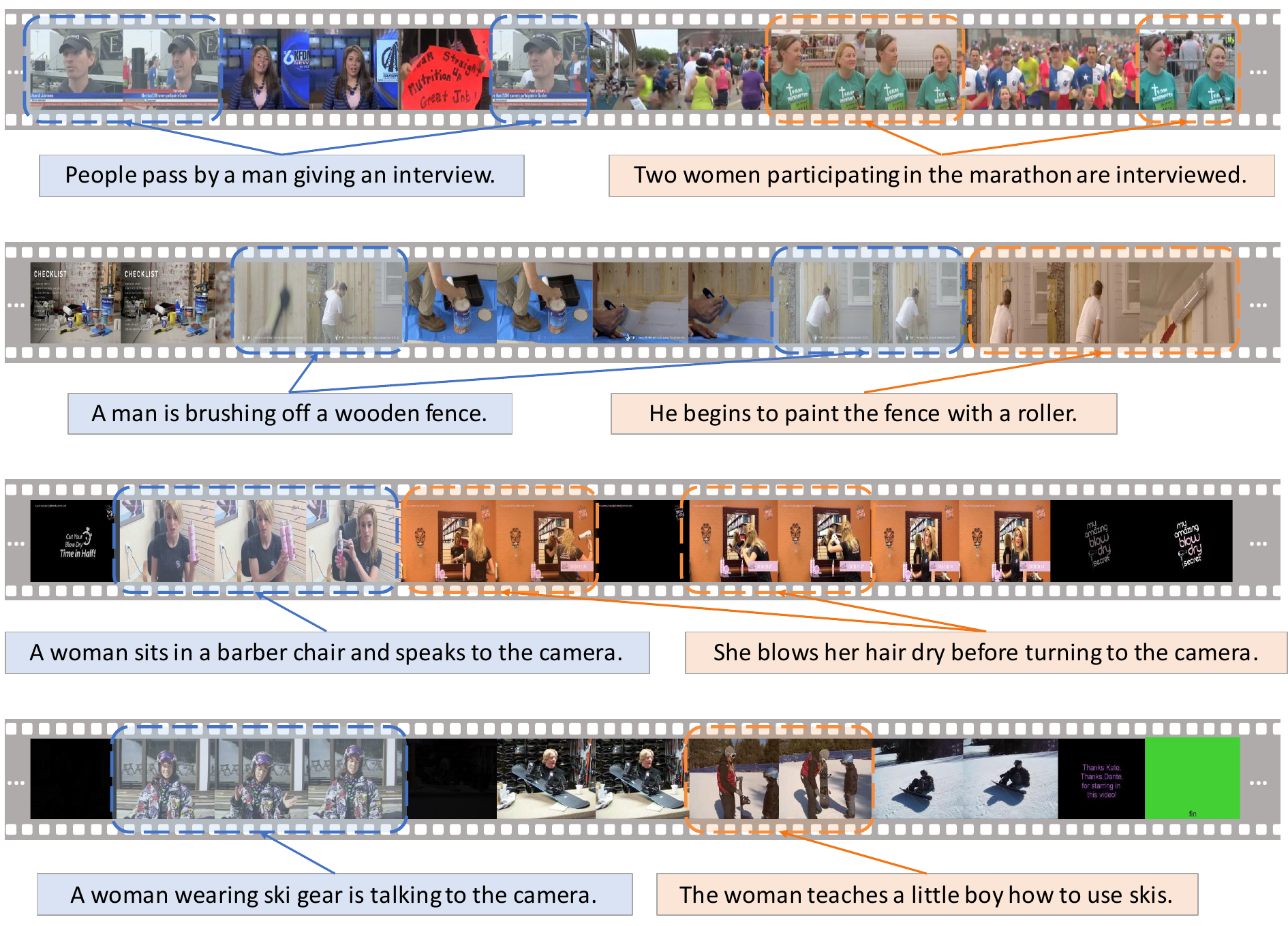} 
\caption{Four examples from the ActivityNet Captions dataset. The videos depict sequences of discontinuous events, as illustrated by the top two cases. Besides, the sampled sequences may contain noisy frames that appear either within the event or at the front or back ends, as demonstrated in the bottom two cases. Event division methods that ensure consecutiveness inadvertently integrate such noisy content.}
\label{fig:discontinue}
\end{figure*}

\subsection{Implementation Details}
For the I3D backbone, following~\cite{prvr,wang2024gmmformer}, we utilize the pre-extracted features from~\cite{zhang2020hierarchicalmultimodalencodermoment,mun2020localglobalvideotextinteractionstemporal} on ActivityNet Captions and Charades-STA for video representation. We use visual features provided by~\cite{lei2020tvr} on TVR. The sentence features used are from~\cite{prvr} on ActivityNet Captions and Charades-STA, and are provided by~\cite{lei2020tvr} on TVR. Features are projected using a trainable FC layer to reduce the dimension before event division.
We apply the clip-level features used in~\cite{wang2024gmmformer} as the input of our video-text alignment. Triplet ranking loss, query diverse loss and info-NCE loss are used for this backbone following~\cite{wang2024gmmformerv2}. For ease of reference, we refer to this as \textbf{I3D} backbone.

For the B32 and L14 backbones, we uniformly sample 32 frames from each video, using CLIP B32/L14~\cite{clip} image encoder as $\phi$ and CLIP's text encoder as $\psi$. The model is trained in an end-to-end manner following~\cite{zhang2023mevtr,qasir}. We follow the training strategy of~\cite{zhang2023mevtr}, e.g., we set the epoch number as 5 for Charades-STA, and 10 for ActivityNet Captions and TVR.
Ablations are conducted on ActivityNet Captions dataset with CLIP-B32 backbone. 
The default VTR matching method is Avg, which first averages the frame features within the event and then calculates the cosine similarity with the text feature.
We provide the pseudocode for constructing the event-aware attention mask in Table~\hyperref[tab:pseudocode]{C}.

We set the number of video bridge tokens $M$ to 2 and the default dimension of features $d$ is 512. 
The number of the key events, $K$, is set adaptively. During inference, on average, $K=4.4$ for Charades-STA, $K=6.2$ for ActivityNet Captions, and $K=7.4$ for TVR. $\lambda$ and $\alpha$ are set to 0.8 and 0.7, respectively. 
The batch size $B$ is set to 128. Our model is implemented in Pytorch 1.8.1 with NVIDIA A40 GPU (48G) on Ubuntu 22.04.2 LTS server.

\textbf{Training Details.} 
We train the model using the BertAdam optimizer with $\beta_1=0.9$, $\beta_2=0.98$, $\epsilon=10^{-6}$, and a maximum gradient norm of 1.0. The learning rates are set to $10^{-7}$ for the pretrained CLIP backbone and $10^{-4}$ for newly introduced modules, following a cosine decay schedule with linear warmup over the first 10\% of training steps. 
We apply a weight decay of 0.2, excluding bias and LayerNorm parameters. 
The learnable logit scale is initialized to 1.0 in log space, with its exponentiated value capped at 100.
Dropout rates are set to 0.1 for the temporal transformer module and 0.3 for other newly introduced modules, while the CLIP backbone uses no dropout. 
The backbone is initialized from pretrained weights, our event-driven interaction module and temporal transformer module are initialized by CLIP's text encoder. Other newly introduced linear and embedding layers are initialized from a normal distribution with a standard deviation of 0.02, with biases initialized to zero, and LayerNorm parameters initialized to unit scale and zero bias. 
All experiments use a fixed random seed of 0 with deterministic CuDNN settings.
For the I3D backbone, we use pre-extracted features, while keeping the remaining training configurations consistent with those of the CLIP-based models.

\subsection{Sensitivity Analysis of IQR-based Threshold Selection}
Our work primarily focuses on event representation modeling, while adopting a lightweight heuristic method for event division. Specifically, this method builds upon the classical Tukey IQR outlier detection approach, which determines an adaptive threshold based on the distribution of inter-frame semantic disparities within each video. However, this statistical approach has inherent limitations in event division.
For instance, when consecutive frames exhibit large but nearly identical disparities, the IQR-based threshold may fail to identify meaningful event boundaries. By default, we adopt the conventional Tukey threshold of $\tau = Q_3 + 1.5 \times IQR$, where 1.5 is a widely used empirical coefficient. 
To examine the sensitivity to threshold selection, we evaluate five different threshold settings, with the results reported in Table~\hyperref[tab:sensitivity]{B}. The results show that excessively large thresholds may lead to under-segmentation and noticeable performance degradation, whereas the model maintains relatively stable performance within a reasonable range around the conventional threshold.

\renewcommand{\thetable}{B}
\label{tab:sensitivity}
\begin{table}[t]
\centering
\caption{Sensitivity analysis of the IQR-based threshold selection for lightweight event division on ActivityNet dataset. Average K denotes the event number on average.}
\begin{tabular}{c|ccc}
\toprule
Threshold Selection & R@1 & SumR & Average K \\
\midrule
$\tau=Q_3+0.5\times IQR$ & 18.0& 198.0& 6.9 \\
$\tau=Q_3+1.0\times IQR$ & 18.2& 199.1& 6.6 \\
$\tau=Q_3+1.5\times IQR$ & 18.2& 198.3& 6.2 \\
$\tau=Q_3+2.0\times IQR$ & 17.8& 196.8& 5.4 \\
$\tau=Q_3+2.5\times IQR$ & 17.5& 195.4& 4.5 \\
\bottomrule
\end{tabular}
\end{table}

\renewcommand{\thetable}{C}
\begin{table}[t]
\label{tab:pseudocode}
\centering
\caption{Pseudocode for event-aware attention mask construction. The input assign is a vector of length N obtained from event division, where frames belonging to the same event share an identical event ID.}
\label{tab:event_mask}
\footnotesize
\resizebox{0.5\textwidth}{!}{
\begin{tabular}{@{}l@{}}
\hline\hline
\multicolumn{1}{@{}l@{}}{\ttfamily
\# assign: event IDs of N frames, e.g., [1, 1, 1, 2, 3, 3]} \\
\ttfamily N = len(assign) \\
\ttfamily event\_mask = assign.unsqueeze(0) == assign.unsqueeze(1) \\
\ttfamily attn\_mask = torch.ones(N + M, N + M, dtype=torch.bool) \\
\ttfamily attn\_mask[M:, M:] = event\_mask \\
\hline\hline
\end{tabular}
}
\end{table}

\end{document}